    \documentclass{article}
    \usepackage{iclr2027_conference,times}

\usepackage{amsmath,amsfonts,bm}

\def\eqref#1{equation~\ref{#1}}

\def\1{\bm{1}}

\DeclareMathAlphabet{\mathsfit}{\encodingdefault}{\sfdefault}{m}{sl}
\SetMathAlphabet{\mathsfit}{bold}{\encodingdefault}{\sfdefault}{bx}{n}

\newcommand{\E}{\mathbb{E}}

\newcommand{\KL}{D_{\mathrm{KL}}}

    \usepackage{hyperref}
    \usepackage{url}
    \usepackage{xurl}
    \usepackage{amsmath,amssymb,amsthm,mathtools}
    \usepackage{booktabs}
    \usepackage{multirow}
    \usepackage{graphicx}
    \usepackage{algorithm}
    \usepackage{algpseudocode}
    \usepackage{cleveref}
    \usepackage{array}
    \usepackage{xcolor}
    \usepackage{placeins}

    \newcommand{\sg}{\operatorname{sg}}
    \newcommand{\loss}{\mathcal{L}}

    \newcommand{\samethanks}{\footnotemark[\value{footnote}]}

    \title{RISE-DMD: Reward-Improved Self-Evolving Distribution Matching Distillation for Black-Box Reward Optimization}

  \newcommand{\riseRepository}{https://github.com/LiHuaMao0810/RISE-DMD-open}
    \author{%
    \makebox[\dimexpr\textwidth-2\tabcolsep\relax][c]{%
    \begin{tabular}{@{}c@{}}
    {\fontfamily{lmr}\fontseries{bx}\selectfont Yixiang Zhou$^1$, An Zhao$^1$, Xuanyi Liu$^3$, Zejian Li$^1$\thanks{Corresponding Authors.}, Yuxiang Xu$^4$,} \\
    {\fontfamily{lmr}\fontseries{bx}\selectfont Qi Zhu$^2$, Sida Peng$^1$\samethanks, Lanyun Zhu$^5$, Tianrun Chen$^{1,2}$, Deyi Ji$^2$\thanks{Project Lead.}} \\
    \textnormal{\small $^1$Zhejiang University \quad $^2$KOKONI 3D, Moxin Technology} \\
    \textnormal{\small $^3$Peking University \quad $^4$University of the Chinese Academy of Sciences \quad $^5$Tongji University} \\
    \end{tabular}}%
  }
  \date{}

    \iclrfinalcopy 
    
\begin{document}
    \maketitle
    \fancyhead{}
    \renewcommand{\headrulewidth}{0pt}

    \begin{abstract}
    Distribution Matching Distillation (DMD) compresses multi-step diffusion models into deterministic few-step generators, yet optimizing black-box rewards remains challenging: scalar evaluations of final samples do not specify the target distribution or marginal velocity field required by DMD. We propose RISE-DMD (Reward-Improved Self-Evolving Distribution Matching Distillation), which introduces a Reward Score field learned via forward-process reinforcement learning (RL) to serve as the DMD target. Because forward-process RL operates on re-noised clean samples without requiring reward gradients, denoising trajectories, or transition likelihoods, the deterministic few-step student can act directly as an on-policy sampler; we instantiate this objective with DiffusionNFT. In each round, on-policy student rollouts and scalar rewards train Reward Score, DMD uses the learned field to update the student, and the updated student generates samples for the next round, allowing the target distribution to evolve with the student. Theoretically, we characterize the population-optimal Reward Score field, its reward-tilted marginals, and a fixed-reference regularized reward-optimization interpretation. On SD3.5 Medium, RISE-DMD achieves the highest mean on five of six preference and quality metrics---including all three held-out metrics---and generalizes to Sana 1.6B, DrawBench, and non-differentiable OCR rewards.
    Code and training configurations are available at \url{\riseRepository}.
    \end{abstract}

    \section{Introduction}
Diffusion models generate high-quality samples, but iterative denoising requires multiple model evaluations. Distribution Matching Distillation (DMD) compresses a multi-step generative model into a deterministic few-step generator by minimizing the KL divergence between the forward-noised teacher and student marginals at each diffusion time and constructing the gradient from their marginal velocity fields, without reproducing the full sampling trajectory \citep{dmd,dmd2}.

Although a few-step generator inherits the capabilities of its pretrained model, it is not directly optimized for specific downstream tasks. For example, the correctness of text in generated images can be evaluated using OCR outputs and edit distance, but such task evaluations typically provide only scalar feedback and no usable end-to-end gradient to the generator. We therefore seek to improve downstream task performance using only black-box rewards while retaining few-step inference efficiency. Direct reward-optimization methods such as DMDR rely on gradients from differentiable reward models and cannot directly handle this type of black-box feedback \citep{dmdrl}.

RT-DM and the Re-DMD component of Reward Forcing incorporate black-box rewards by reweighting the original DMD gradient with terminal rewards \citep{dmdrl,rewardforcing}. Although motivated by reward-tilted target distributions, these updates still rely on the original teacher's marginal velocity field. Because they do not estimate the marginal velocity field of the reward-tilted target itself, the resulting reward-weighted gradient is generally not equivalent to the DMD gradient between the student and that target distribution. Moreover, as the student and teacher distributions become closer, the original DMD gradient becomes smaller, weakening the signal for the reward-weighted update.

We address this problem by proposing RISE-DMD, which explicitly learns the marginal velocity field of a reward-tilted target distribution from the student's own rollouts. We introduce a Reward Score model trained via forward-process reinforcement learning (RL) and instantiate it with DiffusionNFT~\citep{diffusionnft}. Because forward-process RL re-noises clean generated samples rather than relying on denoising trajectories or transition likelihoods, the deterministic four-step student can serve directly as an on-policy sampler, avoiding a separate distillation stage from an RL-tuned multi-step teacher. The population-optimal Reward Score field defines a family of reward-tilted noisy target marginals $q_t$ for the subsequent DMD update. Because the updated student generates samples for the next round, the target distribution evolves together with the student.

\begin{figure}[t]
  \centering
  \includegraphics[width=0.96\linewidth]{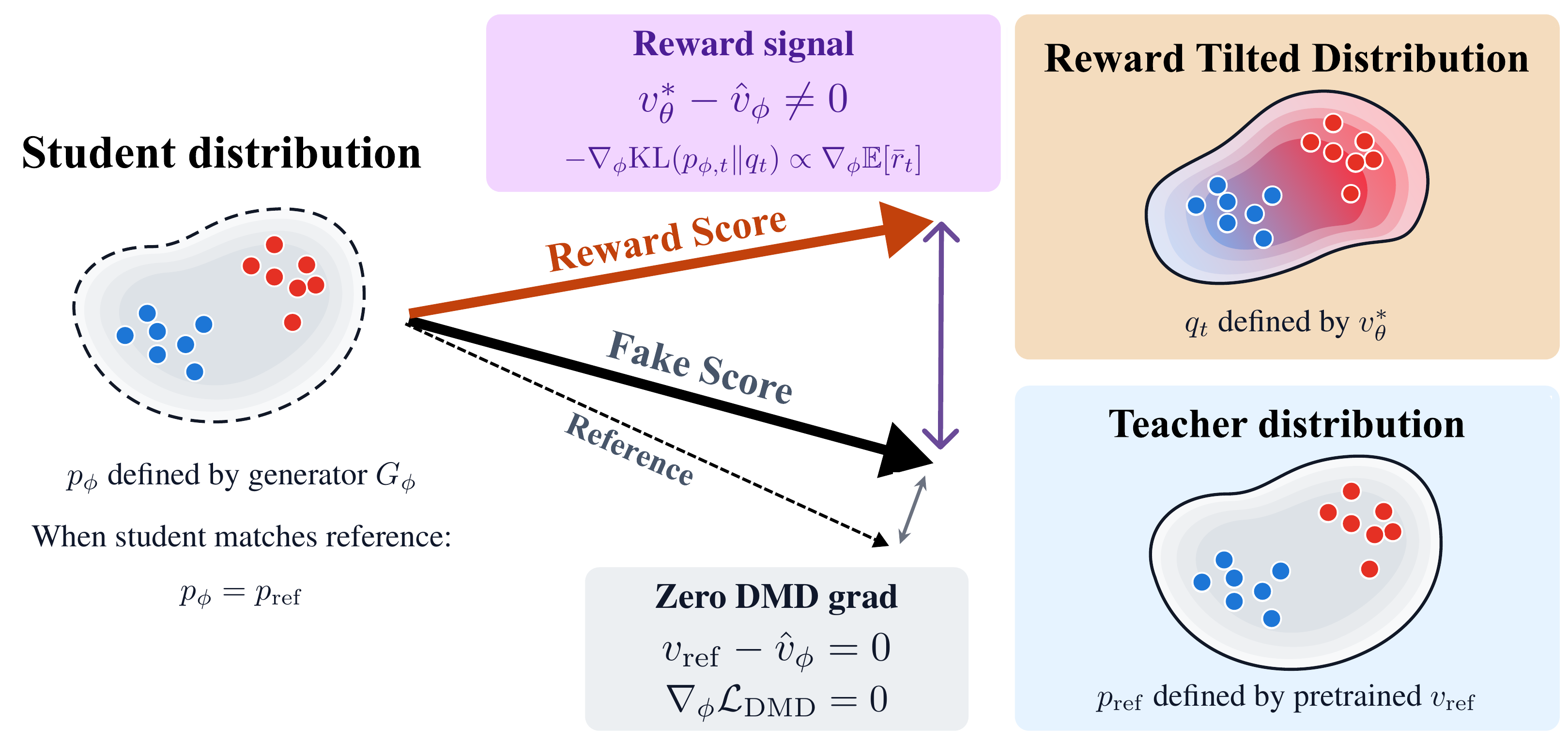}
  \caption{Matched-distribution special case. The student distribution has already matched the fixed teacher/reference distribution, $p_\phi=p_{\mathrm{ref}}$. Consequently, the Fake Score and reference fields coincide, $\hat v_\phi=v_{\mathrm{ref}}$, and the vanilla DMD gradient is zero. Reward Score still provides a reward signal and, through $v_\theta^*$, defines a reward-tilted target distribution $q_t$ distinct from the teacher distribution. The purple arrow indicates this target shift.}
  \label{fig:special-case}
\end{figure}

The matched-distribution special case in Figure~\ref{fig:special-case} makes this distinction explicit. When the teacher and student distributions already match, the original DMD gradient is zero, so a reward-weighted DMD gradient also remains zero. By contrast, the reward-improved marginal velocity field learned by Reward Score can still produce a nonzero DMD update that moves the student distribution toward higher-reward regions.

We evaluate RISE-DMD across model backbones and reward settings. Under a unified four-NFE SD3.5 Medium setting, it obtains the best result on five of the six evaluation metrics. Compared with DMD, HPSv2.1 improves from 0.323 to 0.353, while ImageReward, which was not used for training, improves from 1.305 to 1.519. At comparable reward-stage compute, RISE-DMD also outperforms a two-stage DiffusionNFT-to-DMD baseline on five of six metrics, and remains effective on Sana 1.6B, DrawBench, and a non-differentiable OCR task.

Our contributions are:
\begin{itemize}
    \item \textbf{Black-box reward optimization for DMD.} We propose RISE-DMD, which learns a reward-improved marginal velocity field via forward-process RL on a few-step student's rollouts and uses it as an evolving DMD target.
    \item \textbf{Theoretical characterization.} We characterize the population-optimal Reward Score field, its reward-tilted marginals, and the regularized reward-optimization interpretation under a fixed reference constraint.
    \item \textbf{Unified empirical evaluation.} RISE-DMD ranks first on five of six SD3.5 Medium metrics, outperforms two-stage DiffusionNFT-to-DMD on five of six at comparable budgets, and generalizes to Sana 1.6B, DrawBench, and OCR.
\end{itemize}

    \section{Related Work}
    \subsection{Few-Step Diffusion Distillation}
    Few-step diffusion distillation methods use different training signals. Trajectory and consistency methods learn coarse teacher transitions or enforce consistent predictions along sampling paths, as in Progressive Distillation \citep{progressive,consistency,lcm,tcd,hyper_sd}. Adversarial supervision can be added to distillation, as in Adversarial Diffusion Distillation \citep{add,sdxllightning}. Distribution matching instead minimizes a KL divergence between student and target noisy marginals without requiring paired teacher trajectories, as in DMD and its extensions \citep{dmd,dmd2,tdm,continuousdm}. Other one-step approaches reshape the data--noise coupling or use score-distillation supervision \citep{rectified,instaflow,swiftbrush}.

    \subsection{Reward Optimization for Diffusion and Flow Matching Models}
    Reward optimization for diffusion models and Flow Matching models can be organized by how feedback enters training. Differentiable-reward methods backpropagate through generated samples and therefore require a differentiable scorer \citep{imagereward,alignprop}. Reverse-process policy-gradient methods treat denoising transitions as stochastic actions and optimize scalar rewards with likelihood-ratio objectives and reference constraints \citep{ddpo,dpok,flowgrpo}. Reward- and preference-weighted methods convert scalar scores or pairwise comparisons into weighted denoising or likelihood-based supervision, including objectives that avoid an explicit reward model \citep{rewardweighted,diffusiondpo,d3po}. Forward-process RL methods instead re-noise clean generated samples, as in DiffusionNFT and CRD \citep{diffusionnft,crd}. Unlike reverse-process policy-gradient methods, which require stochastic transition likelihoods and do not directly apply to deterministic few-step generators, forward-process RL avoids trajectory likelihoods and is naturally compatible with few-step sampling.

    \subsection{Reward Optimization for Few-Step Generators}
    Existing approaches introduce rewards into few-step generation through direct reward gradients, reward-weighted distillation, or learned surrogates. Direct reward optimization can be combined with DMD as a distributional regularizer, as in DMDR's joint reward-and-DMD stage \citep{dmdrl}. Reward-weighted distillation uses scalar rewards to rescale the existing DMD update; examples include the RT-DM branch of DMDR and the Re-DMD component of Reward Forcing \citep{dmdrl,rewardforcing}. Learned-surrogate approaches provide a differentiable signal from black-box feedback; TDM-R1 learns a diffusion-parameterized surrogate reward along deterministic generation trajectories \citep{tdmr1}. By contrast, RISE-DMD learns a reward-tilted marginal velocity field as an evolving DMD target, avoiding both differentiable reward assumptions and teacher-field reweighting.

    \section{Preliminaries}
    \label{sec:preliminaries}
    \subsection{Flow Matching}
    \label{sec:flow-matching}
    Flow Matching~\citep{flowmatching} trains a time-dependent velocity field by
    regressing to the conditional velocity of a prescribed probability path. In
    our notation, a clean sample $x_0$ is perturbed with Gaussian noise as
    \begin{equation}
    x_t=\alpha_t x_0+\sigma_t\epsilon,
    \qquad \epsilon\sim\mathcal N(0,I),
    \qquad
    u_t=\dot\alpha_t x_0+\dot\sigma_t\epsilon,
    \label{eq:fm-path}
    \end{equation}
    where $u_t$ is the conditional path velocity. The corresponding marginal
    velocity field is $v_t(x_t)=\E[u_t\mid x_t]$. A velocity model $v_\psi$ is
    fitted with the conditional Flow Matching objective
    \begin{equation}
    \loss_{\mathrm{FM}}(\psi)
    =
    \E_{x_0,t,\epsilon}
    \left[
    \left\|v_\psi(x_t,t)-u_t\right\|_2^2
    \right].
    \label{eq:fm-loss}
    \end{equation}
    The Fake Score and Reward Score objectives below use this same velocity-field
    parameterization, with different targets or reward weights.

    \subsection{Distribution Matching Distillation with Velocity Fields}
    \label{sec:dmd-preliminaries}
    DMD trains a few-step generator by matching its output distribution to a target distribution \citep{dmd,dmd2}. Let $x_0\sim p_\phi$ be a student sample and let $p_{\mathrm{ref}}$ be the fixed reference distribution. Under the shared forward noising process, let $p_{\phi,t}$ and $p_{\mathrm{ref},t}$ denote the corresponding noisy marginals, with marginal velocity fields $v_{\phi,t}$ and $v_{\mathrm{ref},t}$. Ignoring time-dependent weighting factors, the distribution-matching objective is
    \begin{equation}
    \loss_{\mathrm{DMD}}(\phi)
    =\E_t\!\left[\KL(p_{\phi,t}\|p_{\mathrm{ref},t})\right].
    \label{eq:dmd-kl}
    \end{equation}

    After reparameterizing the noisy student state $x_t$, its gradient has the schematic form
    \begin{equation}
    \nabla_\phi\loss_{\mathrm{DMD}}
    \simeq
    \E\!\left[
    \left(\frac{\partial x_t}{\partial\phi}\right)^{\!\mathsf T}
    \left(
    \nabla_{x_t}\log p_{\phi,t}(x_t)
    -
    \nabla_{x_t}\log p_{\mathrm{ref},t}(x_t)
    \right)
    \right].
    \label{eq:dmd-gradient}
    \end{equation}
    For a shared Gaussian forward process, the difference between these two log-density gradients is proportional to the marginal velocity difference,
    \begin{equation}
    \nabla_{x_t}\log p_{\phi,t}
    -
    \nabla_{x_t}\log p_{\mathrm{ref},t}
    \propto
    v_{\phi,t}-v_{\mathrm{ref},t}.
    \label{eq:score-velocity}
    \end{equation}
    Thus, DMD can estimate the score-gradient direction from the difference between the target and student marginal velocity fields. In vanilla DMD, the pretrained teacher supplies $v_{\mathrm{ref}}$. An online Fake Score model $\hat v_\phi$ is fitted to student-generated samples to estimate the marginal velocity field of the current student distribution.

    \subsection{DiffusionNFT Positive--Negative Flow Matching}
    \label{sec:nft-preliminaries}
    DiffusionNFT~\citep{diffusionnft} learns a reward-improved marginal velocity field from generated samples and scalar rewards. It re-noises the samples through the forward process and trains velocity fields by Flow Matching, so data collection does not require reward gradients, denoising trajectories, or transition likelihoods. For the current student distribution $p_\phi$, a normalized reward $r(x_0)\in[0,1]$ implicitly defines positive and negative distributions $p_\phi^+$ and $p_\phi^-$. Specifically,
    \begin{equation}
    p_\phi^+(x_0) \propto r(x_0)p_\phi(x_0),
    \qquad
    p_\phi^-(x_0) \propto (1-r(x_0))p_\phi(x_0).
    \end{equation}
    Let $v^+$, $v^-$, and $v_\phi$ denote the marginal velocity fields of $p_\phi^+$, $p_\phi^-$, and $p_\phi$, respectively. DiffusionNFT shows that $v^+-v_\phi$ and $v_\phi-v^-$ are collinear. This relation allows the two branches to be parameterized by a single trainable velocity field $v_\theta$:
    \begin{equation}
    v_\theta^+ = v_\phi + \beta(v_\theta-v_\phi),
    \qquad
    v_\theta^- = v_\phi - \beta(v_\theta-v_\phi).
    \label{eq:nft-branches}
    \end{equation}
    The two branches are fitted by Flow Matching on the re-noised samples, weighted by $r$ and $1-r$, respectively. Up to normalization constants, this is equivalent to training on the positive and negative distributions. In RISE-DMD, the few-step student provides fresh on-policy samples and rewards each round, allowing Reward Score to learn a reward-improved field relative to the current student distribution. The practical center field and complete objective are given in Section~\ref{sec:Method}.

    \section{RISE-DMD}
    \label{sec:Method}
    \subsection{Overview}
    Each round first draws samples from the four-step student, then learns a reward-improved marginal velocity field, and finally updates the student with DMD. Let $p_{\phi_k}(x_0)$ denote the student sampling distribution and $v_{\theta_k}(x_t,t)$ the reward-improved marginal velocity field learned from the on-policy samples in the current $k^{th}$ iteration. The loop is
    \begin{equation}
    p_{\phi_k}
    \xrightarrow{\mathrm{Reward\ Score\ learning}}
    v_{\theta_k}
    \xrightarrow{\mathrm{DMD\ update}}
    p_{\phi_{k+1}}.
    \label{eq:rise-loop}
    \end{equation}
    The updated student generates samples for the next round, so the learned marginal velocity field and the student distribution evolve together as summarized in \cref{eq:rise-loop}. The data flow is shown in \cref{fig:algorithm}; the notation summary and full training algorithm are provided in Appendix~\ref{app:symbols} and Appendix~\ref{app:algorithm}, whose pseudocode is given in Algorithm~\ref{alg:rise}.

    \begin{figure}[t]
      \centering
      \includegraphics[width=0.96\linewidth]{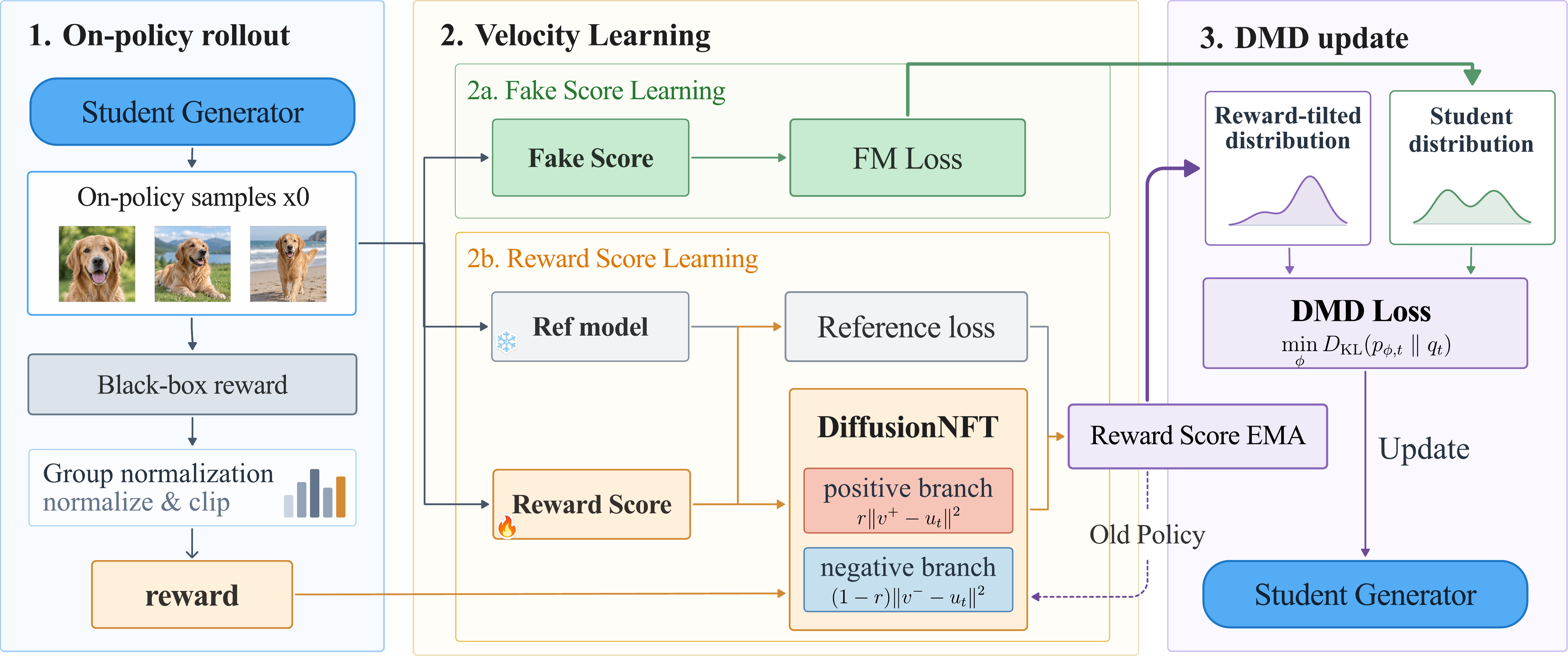}
      \caption{One RISE-DMD training round. (1) The four-step student generates and scores an on-policy buffer, whose rewards weight the positive and negative branches. (2a) Fake Score fits the current student field with \cref{eq:fake-score-loss}. (2b) Reward Score constructs the two branch fields in \cref{eq:reward-branches}, optimizes \cref{eq:reward-score-loss}, and updates its EMA. (3) The updated EMA provides the target-side velocity estimate, while Fake Score estimates the current student field for the DMD update in \cref{eq:student-dmd-loss}.}
      \label{fig:algorithm}
    \end{figure}

    \subsection{Three-Stage Training Procedure}
    As shown in \cref{fig:algorithm}, each round consists of on-policy sampling, marginal velocity-field learning, and a DMD student update. Stage 1 generates and scores samples. Stage 2 updates Fake Score and Reward Score in sequence. Stage 3 freezes both field models and updates only the four-step student.

    \paragraph{Stage 1: on-policy sampling and reward construction.}
    The current four-step student generates a sample buffer $x_0\sim p_\phi$. A black-box evaluator returns a scalar reward for each generated sample. Normalization and clipping produce $r(x_0)\in[0,1]$. We apply Gaussian forward noising to obtain $x_t$, which is used for field learning. The reward $r$ and its complement $1-r$ directly weight the positive and negative Flow Matching branches, respectively. We do not resample from separate positive and negative distributions; both weighted terms are evaluated on the same on-policy samples.

    \paragraph{Stage 2: marginal velocity-field learning.}

    \noindent\textbf{Stage 2a: Fake Score fitting.}
    We first train the Fake Score $\hat v_\phi$ on detached buffer samples to estimate the marginal velocity field $v_\phi$ of the current student distribution $p_\phi$ using \cref{eq:fake-score-loss}:
    \begin{equation}
    \loss_{\mathrm{fake}}
    =
    \mathbb E_{\substack{
    c,t,\epsilon,
    x_0\sim p_\phi(\cdot|c)
    }}
    \left[
    \left\lVert \hat v_\phi(x_t,t)-u_t\right\rVert_2^2
    \right].
    \label{eq:fake-score-loss}
    \end{equation}

    This update optimizes the Fake Score parameters; the student is not updated and $\hat v_\phi$ is frozen in the next stage.

    \noindent\textbf{Stage 2b: Reward Score training.}
    Although the ideal construction in Section~\ref{sec:nft-preliminaries} centers the branches at the current student field $v_\phi$, RISE-DMD uses the detached pre-update EMA field $v_{\bar\theta}$ as a stable old-field proxy. The Fake Score remains reserved for the current-student estimate in Stage~3, while $v_{\bar\theta}$ is fixed during this update.
    The positive and negative branch fields are constructed from the same online Reward Score in \cref{eq:reward-branches}:
    \begin{equation}
    v_\theta^+=v_{\bar\theta}+\beta(v_\theta-v_{\bar\theta}),\qquad
    v_\theta^-=v_{\bar\theta}-\beta(v_\theta-v_{\bar\theta}).
    \label{eq:reward-branches}
    \end{equation}
    Reward Score is optimized by the positive--negative Flow Matching objective together with one fixed-reference regularizer, as shown in \cref{eq:reward-score-loss}:
    \begin{equation}
    \begin{aligned}
    \loss_{\mathrm{RS}}(\theta)
    =\mathbb E_{\substack{
    c,t,\epsilon,
    x_0\sim p_\phi(\cdot\mid c)
    }}\!\Bigg[
    \frac{r}{\beta}
    \left\lVert v_\theta^+-u_t\right\rVert_2^2 
    +\frac{1-r}{\beta}
    \left\lVert v_\theta^--u_t\right\rVert_2^2 
    +\lambda_{\mathrm{ref}}
    \left\lVert v_\theta-\sg(v_{\mathrm{ref}})\right\rVert_2^2
    \Bigg].
    \end{aligned}
    \label{eq:reward-score-loss}
    \end{equation}
    The field $v_{\mathrm{ref}}$ is the frozen reference model (\cref{fig:algorithm}). This objective updates only $\theta$; both $v_{\bar\theta}$ and $v_{\mathrm{ref}}$ are detached. Immediately after the Reward Score optimizer step, we update the EMA parameters and use the resulting field $v_{\bar\theta}$ for the subsequent student update.

    \paragraph{Stage 3: DMD student update.}
    At the DMD query state $x_t$, $\hat v_\phi$ provides the current student field and the updated $v_{\bar\theta}$ provides the target-side velocity estimate. We freeze all field models and update only the four-step student using \cref{eq:student-dmd-loss}:
    \begin{equation}
    \loss_{\mathrm{student}}(\phi)
    =\loss_{\mathrm{DMD}}(v_{\bar\theta},\hat v_\phi).
    \label{eq:student-dmd-loss}
    \end{equation}
    The online Reward Score and frozen reference do not define additional student losses. Because the DMD step is only an approximate projection, the next round reuses the resulting EMA as the detached old-field proxy while the updated student supplies fresh on-policy samples.

    \subsection{Population Optimum of Reward Score without Reference Regularization}
    To characterize the reward-dependent component of the objective, we set $\lambda_{\mathrm{ref}}=0$. Here $r$ denotes the normalized and clipped reward used by DiffusionNFT. For a fixed noisy state $(x_t,t)$, we hold $v_{\bar\theta}$ fixed. Expanding the positive--negative objective given in \cref{eq:reward-score-loss} and minimizing the resulting quadratic objective gives
    \begin{equation}
    v_\theta^*(x_t,t)
    =v_{\bar\theta}(x_t,t)
    +\frac{1}{\beta}
    \E\!\left[(2r-1)(u_t-v_{\bar\theta})\mid x_t\right].
    \label{eq:reward-score-optimum}
    \end{equation}
    Using the Gaussian posterior identity, the optimum in \cref{eq:reward-score-optimum} is written as the reward correction:
    \begin{equation}
    v_\theta^*-v_{\bar\theta}
    =
    \frac{2\xi_t}{\beta}\nabla_{x_t}\bar r_t(x_t),
    \qquad
    \bar r_t(x_t)=\E[r(x_0)\mid x_t].
    \label{eq:reward-correction}
    \end{equation}
    Here $\xi_t$ depends only on the Gaussian noise schedule. Thus, Reward Score adds a reward-dependent correction to the old velocity field. The detailed algebra and the positive-branch interpretation are provided in Appendix~\ref{app:closed-form}, Appendix~\ref{app:gaussian}, and Appendix~\ref{app:positive-branch}.

    \subsection{Reward-Tilted Marginal Distribution and DMD Student Update}
    In the ideal analysis, let $v_{\bar\theta}$ be the marginal velocity field of the current student distribution $p_{\phi,t}$; in practice, it is estimated by the pre-update reward-improved target EMA. Let $q_t$ denote the noisy marginal of the reward-improved target at diffusion time $t$. The velocity--score relation gives
    \begin{equation}
    v_\theta^*-v_{\bar\theta}
    =
    \xi_t\nabla_{x_t}\log\frac{q_t}{p_{\phi,t}}.
    \label{eq:target-score-relation}
    \end{equation}
    Combining \cref{eq:target-score-relation} with the optimum from Section~4.3 and integrating with respect to $x_t$ yields
    \begin{equation}
    q_t(x_t)
    \propto
    p_{\phi,t}(x_t)
    \exp\!\left(
    \frac{2}{\beta}\bar r_t(x_t)
    \right).
    \label{eq:reward-tilted-target}
    \end{equation}
    Thus, Reward Score learns the marginal velocity field of the reward-tilted marginal $q_t$ in \cref{eq:reward-tilted-target}, which changes with the current student distribution.

    For a local student update, we freeze $q_t$ after constructing it from the current rollout. The gradient of its KL divergence at the current student distribution is given in \cref{eq:reward-kl-gradient}:
    \begin{equation}
    \nabla_\phi
    \KL(p_{\phi,t}\|q_t)
    =
    -\frac{2}{\beta}
    \nabla_\phi\E_{p_{\phi,t}}[\bar r_t].
    \label{eq:reward-kl-gradient}
    \end{equation}
    Under the population analysis, with the constructed target $q_t$ held fixed during the local student update, the marginal-velocity difference used by DMD corresponds to ascent on $\mathbb{E}_{p_{\phi,t}}[\bar r_t]$ (Appendix~\ref{app:reward-weighting}). Thus, the update is not merely a sample-wise reweighting of the original DMD gradient. DiffusionNFT provides the positive--negative Flow Matching construction for learning the reward-improved marginal velocity field, while RISE-DMD uses the velocity--score relation to identify the associated reward-tilted marginal and applies DMD to match the student to this target.

    \subsection{Reference-Regularized Target and RLHF-Style Interpretation}
    We further discuss the case when $\lambda_{\mathrm{ref}}>0$.
    The reference regularizer changes the optimization target. Because the Reward Score objective is quadratic, its population-optimal velocity field is given in \cref{eq:regularized-optimum}:
    \begin{equation}
    v_{\mathrm{reg}}^*
    =
    \frac{\beta v_\theta^*+\lambda_{\mathrm{ref}}v_{\mathrm{ref}}}
    {\beta+\lambda_{\mathrm{ref}}}
    =
    \rho v_\theta^*+(1-\rho)v_{\mathrm{ref}},
    \qquad
    \rho=\frac{\beta}{\beta+\lambda_{\mathrm{ref}}}.
    \label{eq:regularized-optimum}
    \end{equation}
    Let $p_{\mathrm{ref},t}$ denote the noisy marginal of the frozen reference model under the same forward process. Using the velocity--score relation and the target from Section~4.4 gives the regularized target:
    \begin{equation}
    \begin{aligned}
    q_t^{\mathrm{reg}}(x_t)
    &\propto
    q_t(x_t)^\rho p_{\mathrm{ref},t}(x_t)^{1-\rho} \\
    &\propto
    p_{\phi,t}(x_t)^\rho
    p_{\mathrm{ref},t}(x_t)^{1-\rho}
    \exp\!\left(
    \frac{2\bar r_t(x_t)}{\beta+\lambda_{\mathrm{ref}}}
    \right).
    \end{aligned}
    \label{eq:regularized-target}
    \end{equation}
    When $\lambda_{\mathrm{ref}}=0$, we have $\rho=1$ and recover the target $q_t$ from Section~4.4. For $\lambda_{\mathrm{ref}}>0$, the reference term is therefore not redundant: it changes both the target distribution and the effective reward coefficient.
    For a local update, we freeze $q_t^{\mathrm{reg}}$. Its gradient at the student distribution is:
    \begin{equation}
    \nabla_\phi
    \KL(p_{\phi,t}\|q_t^{\mathrm{reg}})
    =
    \frac{\lambda_{\mathrm{ref}}}{\beta+\lambda_{\mathrm{ref}}}
    \nabla_\phi
    \KL(p_{\phi,t}\|p_{\mathrm{ref},t})
    -
    \frac{2}{\beta+\lambda_{\mathrm{ref}}}
    \nabla_\phi
    \E_{p_{\phi,t}}[\bar r_t].
    \label{eq:regularized-kl-gradient}
    \end{equation}
    Gradient descent on this KL combines reference regularization with reward ascent. Reference regularization changes the reward coefficient from $2/\beta$ to $2/(\beta+\lambda_{\mathrm{ref}})$. RISE-DMD learns the velocity field corresponding to this target and uses DMD to match the student to it; it does not backpropagate the black-box reward. The full derivation is provided in Appendix~\ref{app:closed-form}.

    \section{Experiments}

    \paragraph{Pick-a-Pic setup.} All methods share the DMD step-1500 initialization, SD3.5 Medium backbone~\citep{sd3}, prompt stream, four-NFE sampler, and 900-update budget. We train RISE-DMD with PickScore, CLIPScore, and HPSv2.1 and reserve Aesthetic, ImageReward, and UnifiedReward for evaluation. Each update processes 48 prompt groups of 24 samples, with matched prompt order and evaluation noise. We evaluate 2,048 Pick-a-Pic prompts with six metrics; detailed reward-processing and batching settings are given in Appendix~\ref{app:exp-details}. We compare DMD, DMD2, RT-DM, DMDR, TDM-R1, and RISE-DMD.

    \subsection{Reward Optimization on Pick-a-Pic and OCR}

    \paragraph{Image preference and quality.} RISE-DMD has the highest mean on five of the six metrics in \cref{tab:main}, including all three held-out metrics (Aesthetic~\citep{laion_aesthetics}, ImageReward~\citep{imagereward}, and UnifiedReward~\citep{unifiedreward}). On CLIPScore, DMDR and RISE-DMD obtain nearly identical means (0.29210 and 0.29208, respectively).

    \begin{table}[t]
    \centering
    \caption{Four-NFE evaluation on Pick-a-Pic with SD3.5 Medium. Values are mean $\pm$ sample standard deviation across three generation seeds. Bold and underlined means rank first and second, respectively.}
    \label{tab:main}
    \scriptsize
    \newcommand{\scorestd}[2]{\mbox{#1\,{\tiny$\pm$\,#2}}}
    \setlength{\tabcolsep}{1pt}
    \begin{tabular*}{\linewidth}{@{\extracolsep{\fill}}lcccccc@{}}
    \toprule
    Method & PickScore $\uparrow$ & CLIPScore $\uparrow$ & HPSv2.1 $\uparrow$ & Aesthetic $\uparrow$ & ImageReward $\uparrow$ & UnifiedReward $\uparrow$ \\
    \midrule
    DMD & \scorestd{21.930}{0.008} & \scorestd{0.28322}{0.00048} & \scorestd{0.3230}{0.0003} & \scorestd{6.091}{0.003} & \scorestd{1.305}{0.007} & \scorestd{0.6901}{0.0017} \\
    \addlinespace[1pt]
    DMD2 & \scorestd{21.970}{0.010} & \scorestd{0.28542}{0.00007} & \scorestd{0.3262}{0.0002} & \scorestd{6.154}{0.002} & \scorestd{1.315}{0.003} & \scorestd{0.6918}{0.0012} \\
    \addlinespace[1pt]
    DMDR & \scorestd{\underline{22.818}}{0.002} & \scorestd{\textbf{0.29210}}{0.00019} & \scorestd{\underline{0.3516}}{0.0002} & \scorestd{6.362}{0.002} & \scorestd{\underline{1.458}}{0.006} & \scorestd{\underline{0.7199}}{0.0015} \\
    \addlinespace[1pt]
    RT-DM & \scorestd{21.781}{0.006} & \scorestd{0.28418}{0.00025} & \scorestd{0.3175}{0.0003} & \scorestd{5.986}{0.007} & \scorestd{1.281}{0.002} & \scorestd{0.6845}{0.0008} \\
    \addlinespace[1pt]
    TDM-R1 & \scorestd{22.401}{0.003} & \scorestd{0.28695}{0.00031} & \scorestd{0.3383}{0.0002} & \scorestd{\underline{6.422}}{0.004} & \scorestd{1.443}{0.003} & \scorestd{0.6894}{0.0013} \\
    \addlinespace[1pt]
    \textbf{RISE-DMD (ours)} & \scorestd{\textbf{22.984}}{0.011} & \scorestd{\underline{0.29208}}{0.00032} & \scorestd{\textbf{0.3532}}{0.0002} & \scorestd{\textbf{6.522}}{0.004} & \scorestd{\textbf{1.519}}{0.004} & \scorestd{\textbf{0.7247}}{0.0011} \\
    \bottomrule
    \end{tabular*}
    \end{table}

\begin{figure*}[t]
      \centering
      \includegraphics[width=0.96\linewidth]{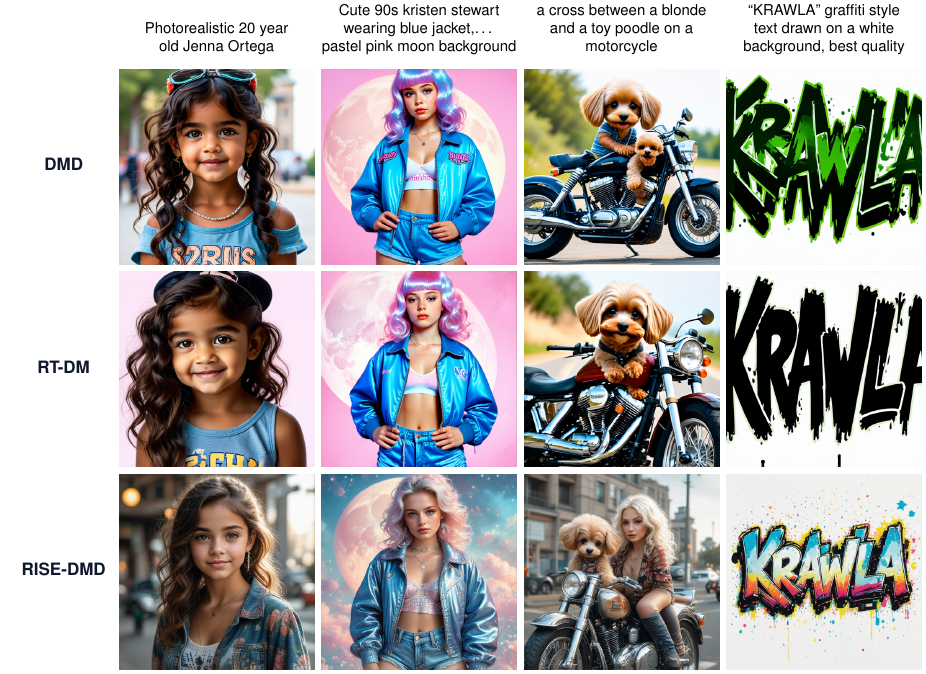}
      \caption{Matched-input comparison of DMD, RT-DM, and RISE-DMD at four NFE.}
      \label{fig:qualitative-main}
    \end{figure*}

    Figure~\ref{fig:qualitative-main} shows a matched-input comparison of DMD, RT-DM, and RISE-DMD; additional examples are provided in Appendix~\ref{app:qualitative}.

    \paragraph{Text accuracy under a black-box reward.} We train with three preference rewards and an OCR reward based on PaddleOCR~\citep{ppocr} and normalized edit distance. RT-DM yields a smaller OCR gain, while TDM-R1 achieves the highest OCR score at the cost of lower scores on several quality metrics and reduced diversity (\cref{tab:ocr-endpoint}). RISE-DMD raises OCR from 0.425 to 0.925 while largely preserving image quality and within-prompt diversity.

    \begin{table}[htbp]
    \centering
    \caption{Four-NFE scores at the DMD step-4000 initialization and after 400 reward-stage updates. OCR and the five preference and quality metrics are means $\pm$ sample standard deviations across three generation seeds. LPIPS is the mean within-prompt pairwise distance. OCR and LPIPS use 1,018 OCR prompts. The other metrics use 2,048 Pick-a-Pic prompts.}
    \label{tab:ocr-endpoint}
    \scriptsize
    \setlength{\tabcolsep}{1pt}
    \begin{tabular*}{\linewidth}{@{\extracolsep{\fill}}lccccccc@{}}
    \toprule
    Method & OCR $\uparrow$ & PickScore $\uparrow$ & HPSv2.1 $\uparrow$ & Aesthetic $\uparrow$ & ImageReward $\uparrow$ & UnifiedReward $\uparrow$ & LPIPS \\
    \midrule
    DMD (4000) & 0.425{\tiny\,$\pm$\,0.009} & 21.861{\tiny\,$\pm$\,0.005} & 0.3202{\tiny\,$\pm$\,0.0002} & 6.059{\tiny\,$\pm$\,0.006} & 1.285{\tiny\,$\pm$\,0.009} & 0.6890{\tiny\,$\pm$\,0.0012} & 0.5984 \\
    RT-DM & 0.681{\tiny\,$\pm$\,0.016} & 21.851{\tiny\,$\pm$\,0.008} & 0.3221{\tiny\,$\pm$\,0.0004} & 6.046{\tiny\,$\pm$\,0.003} & 1.344{\tiny\,$\pm$\,0.009} & 0.6947{\tiny\,$\pm$\,0.0010} & 0.5602 \\
    TDM-R1 & \textbf{0.946}{\tiny\,$\pm$\,0.004} & 20.976{\tiny\,$\pm$\,0.003} & 0.2922{\tiny\,$\pm$\,0.0001} & 6.098{\tiny\,$\pm$\,0.002} & 1.151{\tiny\,$\pm$\,0.003} & 0.6323{\tiny\,$\pm$\,0.0007} & 0.5389 \\
    RISE-DMD & 0.925{\tiny\,$\pm$\,0.001} & 21.863{\tiny\,$\pm$\,0.010} & 0.3164{\tiny\,$\pm$\,0.0002} & 6.272{\tiny\,$\pm$\,0.004} & 1.311{\tiny\,$\pm$\,0.005} & 0.6806{\tiny\,$\pm$\,0.0011} & 0.5892 \\
    \bottomrule
    \end{tabular*}
    \end{table}

    \subsection{Comparison with Two-Stage Reward Optimization and Distillation}

    We compare two ways to train a four-step generator with the same three rewards. In the two-stage baseline, DiffusionNFT~\citep{diffusionnft} first optimizes a multi-step SD3.5 Medium teacher for 190 updates. We then freeze this teacher and distill it with DMD for 4,000 steps. \Cref{tab:two-stage} reports the teacher with its native 25-step DPM2 sampler and the two students with four-step Euler sampling. At four steps, RISE-DMD achieves higher mean scores on five of six metrics. The two-stage student scores higher on CLIPScore.

    \begin{table}[tbp]
    \centering
    \caption{Two-stage DiffusionNFT (NFT) distillation and RISE-DMD on the same 2,048 Pick-a-Pic prompts. Metric values are means $\pm$ sample standard deviations over three generation seeds per model. Bold marks the higher four-step mean. GPU-hours are summed over eight A100s. For NFT $\to$ DMD, the two terms give teacher optimization and student distillation costs. The RISE-DMD cost covers 900 joint updates after DMD step-1500 warm-up (warm-up excluded), including Reward Score and Fake Score training.}
    \label{tab:two-stage}
    \scriptsize
    \newcommand{\scorestd}[2]{\mbox{#1\,{\tiny$\pm$\,#2}}}
    \setlength{\tabcolsep}{1pt}
    \resizebox{\linewidth}{!}{\begin{tabular}{@{}lccccccr@{}}
    \toprule
    Method & PickScore $\uparrow$ & CLIPScore $\uparrow$ & HPSv2.1 $\uparrow$ & Aesthetic $\uparrow$ & ImageReward $\uparrow$ & UnifiedReward $\uparrow$  & GPU-h \\
    \midrule
    NFT teacher & \scorestd{21.970}{0.002} & \scorestd{0.30476}{0.00038} & \scorestd{0.3238}{0.0001} & \scorestd{5.971}{0.006} & \scorestd{1.491}{0.000} & \scorestd{0.6856}{0.0008}  & 212.0 \\
    NFT $\to$ DMD & \scorestd{21.935}{0.009} & \scorestd{\textbf{0.30776}}{0.00029} & \scorestd{0.3346}{0.0002} & \scorestd{5.777}{0.004} & \scorestd{1.459}{0.003} & \scorestd{0.6905}{0.0011}  & $212.0+17.7$ \\
    RISE-DMD & \scorestd{\textbf{22.984}}{0.011} & \scorestd{0.29208}{0.00032} & \scorestd{\textbf{0.3532}}{0.0002} & \scorestd{\textbf{6.522}}{0.004} & \scorestd{\textbf{1.519}}{0.004} & \scorestd{\textbf{0.7247}}{0.0011}  & 212.6 \\
    \bottomrule
    \end{tabular}}
    \end{table}

    Three factors explain this gap. First, the first two rows of \cref{tab:two-stage} show that some of the optimized teacher's gains are lost during four-step distillation, whereas RISE-DMD optimizes the deployed four-step generator directly. Second, each RISE-DMD update is substantially cheaper: at comparable reward-stage budgets on eight A100s, RISE-DMD learns from 1,036,800 on-policy rollouts versus 218,880 for DiffusionNFT (106\,s vs.\ 502\,s per 1,152-sample update), reflecting both cheaper four-step rollouts (vs.\ 25 DPM2 steps) and fewer field-supervision times per sample. Third, the learned field plays a different role: in DiffusionNFT it generates samples directly, so errors can accumulate along the 25-step trajectory, whereas RISE-DMD queries Reward Score only at random times as a DMD target direction, averaging individual field errors across student updates. Consequently, two supervision times per sample suffice in this experiment, compared with 24 in DiffusionNFT (see \cref{tab:time-sensitivity} in the appendix for the 2/4/8-time study).

    \subsection{Generalization across Prompts and Backbones}

    We also evaluate generalization beyond the training prompt distribution on DrawBench~\citep{drawbench}. We use the \texttt{test.txt} file released with DiffusionNFT~\citep{diffusionnft}, which contains 200 unique prompts repeated five times. All methods share the prompt order, initial noise, base random seed, SD3.5 Medium backbone, and four-NFE sampling configuration. Results are reported in \cref{tab:drawbench}.

    \begin{table}[t]
    \centering
    \caption{Four-NFE evaluation on DrawBench with SD3.5 Medium. Values are mean $\pm$ sample standard deviation across three generation seeds. Bold and underlined means rank first and second, respectively.}
    \label{tab:drawbench}
    \scriptsize
    \newcommand{\scorestd}[2]{\mbox{#1\,{\tiny$\pm$\,#2}}}
    \setlength{\tabcolsep}{1pt}
    \begin{tabular*}{\linewidth}{@{\extracolsep{\fill}}lcccccc@{}}
    \toprule
    Method & PickScore $\uparrow$ & CLIPScore $\uparrow$ & HPSv2.1 $\uparrow$ & Aesthetic $\uparrow$ & ImageReward $\uparrow$ & UnifiedReward $\uparrow$ \\
    \midrule
    DMD & \scorestd{22.5770}{0.0004} & \scorestd{0.28298}{0.00005} & \scorestd{0.3096}{0.0001} & \scorestd{5.543}{0.005} & \scorestd{1.178}{0.013} & \scorestd{0.6375}{0.0018} \\
    \addlinespace[1pt]
    DMD2 & \scorestd{22.5941}{0.0257} & \scorestd{0.28466}{0.00021} & \scorestd{0.3118}{0.0003} & \scorestd{5.600}{0.005} & \scorestd{1.171}{0.005} & \scorestd{0.6421}{0.0021} \\
    \addlinespace[1pt]
    DMDR & \scorestd{\underline{23.1658}}{0.0271} & \scorestd{0.28645}{0.00036} & \scorestd{\underline{0.3299}}{0.0007} & \scorestd{5.812}{0.006} & \scorestd{1.281}{0.010} & \scorestd{\underline{0.6589}}{0.0071} \\
    \addlinespace[1pt]
    RT-DM & \scorestd{22.5406}{0.0094} & \scorestd{0.28570}{0.00013} & \scorestd{0.3059}{0.0004} & \scorestd{5.480}{0.008} & \scorestd{1.189}{0.006} & \scorestd{0.6347}{0.0036} \\
    \addlinespace[1pt]
    TDM-R1 & \scorestd{22.9781}{0.0072} & \scorestd{\textbf{0.28833}}{0.00026} & \scorestd{0.3234}{0.0004} & \scorestd{\underline{5.926}}{0.004} & \scorestd{\underline{1.374}}{0.011} & \scorestd{0.6552}{0.0011} \\
    \addlinespace[1pt]
    \textbf{RISE-DMD (ours)} & \scorestd{\textbf{23.4767}}{0.0058} & \scorestd{\underline{0.28679}}{0.00031} & \scorestd{\textbf{0.3311}}{0.0001} & \scorestd{\textbf{5.966}}{0.016} & \scorestd{\textbf{1.375}}{0.006} & \scorestd{\textbf{0.6757}}{0.0021} \\
    \bottomrule
    \end{tabular*}
    \end{table}

    RISE-DMD has the highest mean on five DrawBench metrics; TDM-R1 leads on CLIPScore (0.28833), followed by RISE-DMD (0.28679). We further test transfer across model backbones by applying the same comparison to Sana 1.6B~\citep{sana} at 1024 pixels, where RISE-DMD again leads on five of six metrics (\cref{tab:sana}), supporting transfer across architectures and resolutions.

    \begin{table}[t]
    \centering
    \caption{Sana 1.6B results under a four-NFE setting.}
    \label{tab:sana}
    \scriptsize
    \setlength{\tabcolsep}{2.5pt}
    \begin{tabular}{lcccccc}
    \toprule
    Method & PickScore $\uparrow$ & CLIPScore $\uparrow$ & HPSv2.1 $\uparrow$ & Aesthetic $\uparrow$ & ImageReward $\uparrow$ & UnifiedReward $\uparrow$ \\
    \midrule
    DMD & 21.624 & \underline{0.279} & 0.314 & \underline{6.331} & 1.216 & 0.688 \\
    RT-DM & \underline{21.649} & \textbf{0.280} & \underline{0.316} & 6.319 & \underline{1.244} & \underline{0.691} \\
    \textbf{RISE-DMD (ours)} & \textbf{22.244} & 0.275 & \textbf{0.331} & \textbf{6.576} & \textbf{1.269} & \textbf{0.699} \\
    \bottomrule
    \end{tabular}
    \end{table}

    \subsection{Ablation Studies}

\begin{figure}[t]
      \centering
      \definecolor{riseBlue}{rgb}{0.090,0.412,0.667}
      \definecolor{riseRed}{rgb}{0.776,0.157,0.157}
      \definecolor{riseOrangeRed}{rgb}{0.761,0.231,0.133}
      \definecolor{riseAmber}{rgb}{0.847,0.549,0.000}
      \scriptsize
      \makebox[\linewidth][c]{\textbf{(a)}~Previous-field source ($v_{\mathrm{old}}$)\hspace{1.0em}%
      \textcolor{riseBlue}{\rule[0.5ex]{1.2em}{1.6pt}}~Reward Score EMA as $v_{\mathrm{old}}$\hspace{0.9em}%
      \textcolor{riseRed}{\rule[0.5ex]{1.2em}{1.6pt}}~Fake Score as $v_{\mathrm{old}}$}\\[2pt]
      \includegraphics[width=0.82\linewidth,trim=18bp 14bp 38bp 158bp,clip]{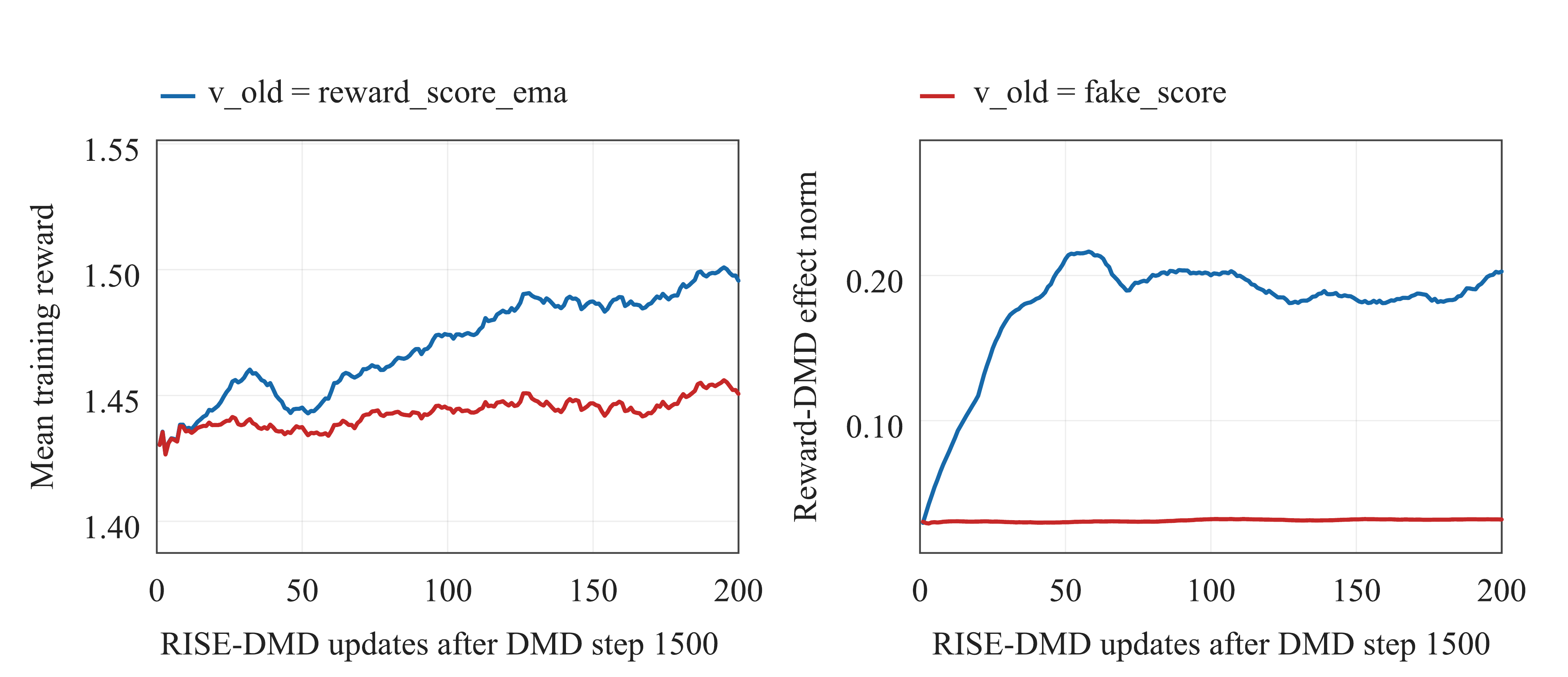}\\[4pt]
      \makebox[\linewidth][c]{\textbf{(b)}~Reward-field objective\hspace{0.9em}%
      \textcolor{riseOrangeRed}{\rule[0.5ex]{1.2em}{1.6pt}}~Linear weighted FM ($w=r$)\hspace{0.8em}%
      \textcolor{riseAmber}{\rule[0.5ex]{1.2em}{1.6pt}}~Exp.\ weighted FM\hspace{0.8em}%
      \textcolor{riseBlue}{\rule[0.5ex]{1.2em}{1.6pt}}~RISE-DMD (group std.)}\\[2pt]
      \includegraphics[width=0.82\linewidth,trim=18bp 14bp 38bp 158bp,clip]{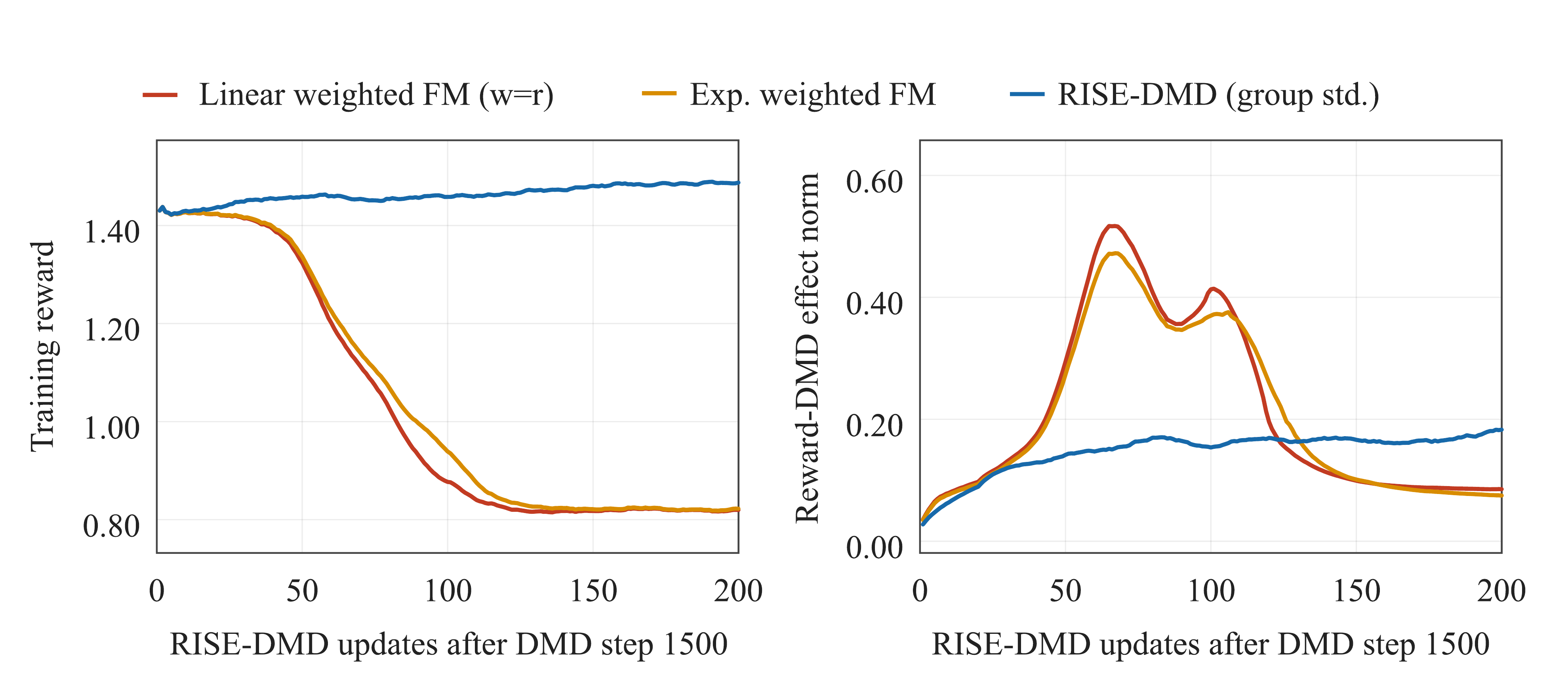}
      \caption{Controlled 200-update ablations after DMD step~1500: (a) previous-field source ($v_{\mathrm{old}}$) and (b) reward-field learning objective.}
      \label{fig:ablation-combined}
    \end{figure}

    We first examine the choice of the previous-field estimate. In this controlled 200-update record, using the Reward Score EMA as $v_{\bar\theta}$ (shown as $v_{\mathrm{old}}$) gives higher online reward and a larger Reward-DMD field change. Figure~\ref{fig:ablation-combined}(a) shows all 200 updates. The EMA provides a gradually changing reference for learning the reward-driven velocity correction.

    We next compare the positive--negative objective with linear and exponential reward-weighted Flow Matching. Over 200 updates, both weighted variants decrease from an online reward of about 1.430 to 0.82, whereas RISE-DMD reaches 1.511 (Figure~\ref{fig:ablation-combined}(b)). This result supports the positive--negative objective as the more effective reward-field learning signal in the present on-policy few-step setting; matched-input examples are provided in Appendix~\ref{app:qualitative}.

    We also compare reward normalization and clipping under the same training
    protocol. Group std with $\mathrm{clip}=1.0$ improves HPSv2.1, ImageReward,
    and UnifiedReward and is used in the main experiment; the full comparison is
    reported in Appendix~\ref{app:reward-normalization}.

    \paragraph{OCR stability.} Starting from the earlier DMD step-1500 checkpoint, the Type-1 Reward Score EMA raises OCR from 0.412 to 0.889 after 300 updates on the same 1,018 evaluation prompts. The online reward curves in Appendix~\ref{app:ocr-curves} show that Type-1 improves faster initially and later degrades. Type-2 improves more slowly and remains stable over the longer training interval.

    \section{Discussion and Conclusion}
    RISE-DMD converts terminal scalar rewards into a per-round reward-tilted target that a deterministic four-step student can match. Experiments on SD3.5 Medium, Sana 1.6B, held-out prompts, and a non-differentiable OCR task demonstrate improved few-step generation and black-box reward optimization using scalar feedback only. Our analysis characterizes the population objective under a squared loss, an ideal old field, and a fixed per-round target; it does not establish global convergence of the practical neural training procedure or monotonic improvement of the terminal reward.

    \FloatBarrier
    \subsection*{AI use statement}
    We used generative AI tools to aid manuscript prose and to check LaTeX organization, citations, and cross-references. We did not use generative AI tools to generate experimental data, numerical results, or scientific claims; other required-disclosure categories are not applicable to this work. The authors reviewed these outputs against the manuscript and source records, verified the citations and references, and take responsibility for the final manuscript.

    \subsection*{Reproducibility statement}
    The main text defines the RISE-DMD objective and update order. The appendix provides the notation, training pseudocode, closed-form derivations, Gaussian forward-process identity, reward normalization settings, and matched evaluation protocols. The reported comparisons use shared prompts, fixed seeds, and the same four-NFE sampler within each study.
    Code, training configurations, and evaluation scripts are available at \url{\riseRepository}, released SD3.5 Medium checkpoints are hosted at \url{https://huggingface.co/LiHuaMao-0810/RISE-DMD}, and the project page is available at \url{https://lihuamao0810.github.io/RISE-DMD-open/}. Note that the released checkpoints use the updated repository recipe (1:3 alternating updates with the frozen initial Fake Score reference after DMD step-4000 warm-up), which is kept separate from the paper's controlled DMD-1500 comparison tables.

    \subsection*{Acknowledgements}

    This work was funded under the National Science Foundation of China (Grant No. 625B2169, 62576306), ZJU Kunpeng \& Ascend Center of Excellence, Dream Set Off - Kunpeng \& Ascend Seed Program, and Shanghai QiYuan Innovation Foundation (QY2026-QN-Tongji-005).

    \clearpage
    \bibliography{iclr2027_conference}

@inproceedings{ddpo,
  author = {Black, Kevin and Janner, Michael and Du, Yilun and Kostrikov, Ilya and Levine, Sergey},
  title = {Training Diffusion Models with Reinforcement Learning},
  booktitle = {International Conference on Learning Representations},
  year = {2024},
  url = {https://proceedings.iclr.cc/paper_files/paper/2024/hash/14f75513f0f1ca01de1e826b52e6b840-Abstract-Conference.html}
}

@inproceedings{dpok,
  author = {Fan, Ying and Watkins, Olivia and Du, Yuqing and Liu, Hao and Ryu, Moonkyung and Boutilier, Craig and Abbeel, Pieter and Ghavamzadeh, Mohammad and Lee, Kangwook and Lee, Kimin},
  title = {{DPOK}: Reinforcement Learning for Fine-tuning Text-to-Image Diffusion Models},
  booktitle = {Advances in Neural Information Processing Systems},
  volume = {36},
  year = {2023},
  url = {https://proceedings.neurips.cc/paper_files/paper/2023/hash/fc65fab891d83433bd3c8d966edde311-Abstract.html}
}

@inproceedings{clipscore,
  author = {Hessel, Jack and Holtzman, Ari and Forbes, Maxwell and Le Bras, Ronan and Choi, Yejin},
  title = {{CLIPScore}: A Reference-free Evaluation Metric for Image Captioning},
  booktitle = {Proceedings of the 2021 Conference on Empirical Methods in Natural Language Processing},
  pages = {7514--7528},
  year = {2021},
  url = {https://aclanthology.org/2021.emnlp-main.595/}
}

@inproceedings{lora,
  author = {Hu, Edward J. and Shen, Yelong and Wallis, Phillip and Allen-Zhu, Zeyuan and Li, Yuanzhi and Wang, Shean and Wang, Lu and Chen, Weizhu},
  title = {{LoRA}: Low-Rank Adaptation of Large Language Models},
  booktitle = {International Conference on Learning Representations},
  year = {2022},
  url = {https://openreview.net/pdf?id=nZeVKeeFYf9}
}

@inproceedings{dmdrl,
  author = {Jiang, Dengyang and Liu, Dongyang and Wang, Zanyi and Wu, Qilong and Li, Liuzhuozheng and Li, Hengzhuang and Jin, Xin and Lu, Changsheng and Li, Zhen and Wang, Mengmeng and Hoi, Steven and Gao, Peng and Yang, Harry},
  title = {Distribution Matching Distillation Meets Reinforcement Learning},
  booktitle = {European Conference on Computer Vision},
  pages = {281--299},
  year = {2026},
  doi = {10.1007/978-3-032-37550-6_16},
  url = {https://link.springer.com/chapter/10.1007/978-3-032-37550-6_16}
}

@inproceedings{pickapic,
  author = {Kirstain, Yuval and Polyak, Adam and Singer, Uriel and Matiana, Shahbuland and Penna, Joe and Levy, Omer},
  title = {{Pick-a-Pic}: An Open Dataset of User Preferences for Text-to-Image Generation},
  booktitle = {Advances in Neural Information Processing Systems},
  volume = {36},
  year = {2023},
  url = {https://proceedings.neurips.cc/paper_files/paper/2023/hash/73aacd8b3b05b4b503d58310b523553c-Abstract-Conference.html}
}

@article{rewardweighted,
  author = {Lee, Kimin and Liu, Hao and Ryu, Moonkyung and Watkins, Olivia and Du, Yuqing and Boutilier, Craig and Abbeel, Pieter and Ghavamzadeh, Mohammad and Gu, Shixiang Shane},
  title = {Aligning Text-to-Image Models using Human Feedback},
  journal = {arXiv preprint arXiv:2302.12192},
  year = {2023},
  eprint = {2302.12192},
  archivePrefix = {arXiv},
  url = {https://arxiv.org/abs/2302.12192}
}

@article{sdxllightning,
  author = {Lin, Shanchuan and Wang, Anran and Yang, Xiao},
  title = {{SDXL-Lightning}: Progressive Adversarial Diffusion Distillation},
  journal = {arXiv preprint arXiv:2402.13929},
  year = {2024},
  eprint = {2402.13929},
  archivePrefix = {arXiv},
  url = {https://arxiv.org/abs/2402.13929}
}

@inproceedings{flowmatching,
  author = {Lipman, Yaron and Chen, Ricky T. Q. and Ben-Hamu, Heli and Nickel, Maximilian and Le, Matthew},
  title = {Flow Matching for Generative Modeling},
  booktitle = {International Conference on Learning Representations},
  year = {2023},
  url = {https://mlanthology.org/iclr/2023/lipman2023iclr-flow/}
}

@inproceedings{flowgrpo,
  author = {Liu, Jie and Liu, Gongye and Liang, Jiajun and Li, Yangguang and Liu, Jiaheng and Wang, Xintao and Wan, Pengfei and Zhang, Di and Ouyang, Wanli},
  title = {{Flow-GRPO}: Training Flow Matching Models via Online {RL}},
  booktitle = {Advances in Neural Information Processing Systems},
  volume = {38, Main Conference},
  pages = {40783--40818},
  year = {2025},
  doi = {10.52202/085713-1362},
  url = {https://proceedings.neurips.cc/paper_files/paper/2025/hash/3a10c46572628d58cb44fb705f25cbbf-Abstract-Conference.html}
}

@article{continuousdm,
  author = {Liu, Tao and Yan, Hao and Chen, Mengting and Hu, Taihang and Yue, Zhengrong and Pan, Zihao and Lan, Jinsong and Zhu, Xiaoyong and Cheng, Ming-Ming and Zheng, Bo and Wang, Yaxing},
  title = {Continuous-Time Distribution Matching for Few-Step Diffusion Distillation},
  journal = {arXiv preprint arXiv:2605.06376},
  year = {2026},
  eprint = {2605.06376},
  archivePrefix = {arXiv},
  url = {https://arxiv.org/abs/2605.06376}
}

@inproceedings{rectified,
  author = {Liu, Xingchao and Gong, Chengyue and Liu, Qiang},
  title = {Flow Straight and Fast: Learning to Generate and Transfer Data with Rectified Flow},
  booktitle = {International Conference on Learning Representations},
  year = {2023},
  url = {https://mlanthology.org/iclr/2023/liu2023iclr-flow/}
}

@inproceedings{instaflow,
  author = {Liu, Xingchao and Zhang, Xiwen and Ma, Jianzhu and Peng, Jian and Liu, Qiang},
  title = {{InstaFlow}: One Step is Enough for High-Quality Diffusion-Based Text-to-Image Generation},
  booktitle = {International Conference on Learning Representations},
  year = {2024},
  url = {https://proceedings.iclr.cc/paper_files/paper/2024/hash/4dc37a7bc61057252ce043fa3b83aac2-Abstract-Conference.html}
}

@inproceedings{rewardforcing,
  author = {Lu, Yunhong and Zeng, Yanhong and Li, Haobo and Ouyang, Hao and Wang, Qiuyu and Cheng, Ka Leong and Zhu, Jiapeng and Cao, Hengyuan and Zhang, Zhipeng and Zhu, Xing and Shen, Yujun and Zhang, Min},
  title = {Reward Forcing: Efficient Streaming Video Generation with Rewarded Distribution Matching Distillation},
  booktitle = {Proceedings of the IEEE/CVF Conference on Computer Vision and Pattern Recognition (CVPR)},
  pages = {34385--34397},
  year = {2026},
  url = {https://openaccess.thecvf.com/content/CVPR2026/html/Lu_Reward_Forcing_Efficient_Streaming_Video_Generation_with_Rewarded_Distribution_Matching_CVPR_2026_paper.html}
}

@article{lcm,
  author = {Luo, Simian and Tan, Yiqin and Huang, Longbo and Li, Jian and Zhao, Hang},
  title = {Latent Consistency Models: Synthesizing High-Resolution Images with Few-Step Inference},
  journal = {arXiv preprint arXiv:2310.04378},
  year = {2023},
  eprint = {2310.04378},
  archivePrefix = {arXiv},
  url = {https://arxiv.org/abs/2310.04378}
}

@inproceedings{tdm,
  author = {Luo, Yihong and Hu, Tianyang and Sun, Jiacheng and Cai, Yujun and Tang, Jing},
  title = {Learning Few-Step Diffusion Models by Trajectory Distribution Matching},
  booktitle = {Proceedings of the IEEE/CVF International Conference on Computer Vision (ICCV)},
  pages = {17719--17728},
  year = {2025},
  url = {https://openaccess.thecvf.com/content/ICCV2025/html/Luo_Learning_Few-Step_Diffusion_Models_by_Trajectory_Distribution_Matching_ICCV_2025_paper.html}
}

@article{tdmr1,
  author = {Luo, Yihong and Hu, Tianyang and Luo, Weijian and Tang, Jing},
  title = {{TDM-R1}: Reinforcing Few-Step Diffusion Models with Non-Differentiable Reward},
  journal = {arXiv preprint arXiv:2603.07700},
  year = {2026},
  eprint = {2603.07700},
  archivePrefix = {arXiv},
  url = {https://arxiv.org/abs/2603.07700}
}

@inproceedings{swiftbrush,
  author = {Nguyen, Thuan Hoang and Tran, Anh},
  title = {{SwiftBrush}: One-Step Text-to-Image Diffusion Model with Variational Score Distillation},
  booktitle = {Proceedings of the IEEE/CVF Conference on Computer Vision and Pattern Recognition (CVPR)},
  pages = {7807--7816},
  year = {2024},
  url = {https://openaccess.thecvf.com/content/CVPR2024/html/Nguyen_SwiftBrush_One-Step_Text-to-Image_Diffusion_Model_with_Variational_Score_Distillation_CVPR_2024_paper.html}
}

@article{alignprop,
  author = {Prabhudesai, Mihir and Goyal, Anirudh and Pathak, Deepak and Fragkiadaki, Katerina},
  title = {Aligning Text-to-Image Diffusion Models with Reward Backpropagation},
  journal = {arXiv preprint arXiv:2310.03739},
  year = {2023},
  eprint = {2310.03739},
  archivePrefix = {arXiv},
  url = {https://arxiv.org/abs/2310.03739}
}

@inproceedings{clip,
  author = {Radford, Alec and Kim, Jong Wook and Hallacy, Chris and Ramesh, Aditya and Goh, Gabriel and Agarwal, Sandhini and Sastry, Girish and Askell, Amanda and Mishkin, Pamela and Clark, Jack and Krueger, Gretchen and Sutskever, Ilya},
  title = {Learning Transferable Visual Models From Natural Language Supervision},
  booktitle = {Proceedings of the 38th International Conference on Machine Learning},
  volume = {139},
  pages = {8748--8763},
  year = {2021},
  url = {https://proceedings.mlr.press/v139/radford21a.html}
}

@inproceedings{hyper_sd,
  author = {Ren, Yuxi and Xia, Xin and Lu, Yanzuo and Zhang, Jiacheng and Wu, Jie and Xie, Pan and Wang, Xing and Xiao, Xuefeng},
  title = {{Hyper-SD}: Trajectory Segmented Consistency Model for Efficient Image Synthesis},
  booktitle = {Advances in Neural Information Processing Systems},
  volume = {37},
  year = {2024},
  url = {https://proceedings.neurips.cc/paper_files/paper/2024/hash/d4e1c24ac41ff0b82ca1b171731f0b23-Abstract-Conference.html}
}

@inproceedings{progressive,
  author = {Salimans, Tim and Ho, Jonathan},
  title = {Progressive Distillation for Fast Sampling of Diffusion Models},
  booktitle = {International Conference on Learning Representations},
  year = {2022},
  url = {https://openreview.net/pdf?id=TIdIXIpzhoI}
}

@inproceedings{add,
  author = {Sauer, Axel and Lorenz, Dominik and Blattmann, Andreas and Rombach, Robin},
  title = {Adversarial Diffusion Distillation},
  booktitle = {European Conference on Computer Vision},
  year = {2024},
  url = {https://www.ecva.net/papers/eccv_2024/papers_ECCV/html/11557_ECCV_2024_paper.php}
}

@inproceedings{consistency,
  author = {Song, Yang and Dhariwal, Prafulla and Chen, Mark and Sutskever, Ilya},
  title = {Consistency Models},
  booktitle = {Proceedings of the 40th International Conference on Machine Learning},
  volume = {202},
  pages = {32211--32252},
  year = {2023},
  url = {https://proceedings.mlr.press/v202/song23a.html}
}

@inproceedings{diffusiondpo,
  author = {Wallace, Bram and Dang, Meihua and Rafailov, Rafael and Zhou, Linqi and Lou, Aaron and Purushwalkam, Senthil and Ermon, Stefano and Xiong, Caiming and Joty, Shafiq and Naik, Nikhil},
  title = {Diffusion Model Alignment Using Direct Preference Optimization},
  booktitle = {Proceedings of the IEEE/CVF Conference on Computer Vision and Pattern Recognition (CVPR)},
  pages = {8228--8238},
  year = {2024},
  url = {https://openaccess.thecvf.com/content/CVPR2024/html/Wallace_Diffusion_Model_Alignment_Using_Direct_Preference_Optimization_CVPR_2024_paper.html}
}

@article{hpsv2,
  author = {Wu, Xiaoshi and Hao, Yiming and Sun, Keqiang and Chen, Yixiong and Zhu, Feng and Zhao, Rui and Li, Hongsheng},
  title = {Human Preference Score v2: A Solid Benchmark for Evaluating Human Preferences of Text-to-Image Synthesis},
  journal = {arXiv preprint arXiv:2306.09341},
  year = {2023},
  eprint = {2306.09341},
  archivePrefix = {arXiv},
  url = {https://arxiv.org/abs/2306.09341}
}

@inproceedings{imagereward,
  author = {Xu, Jiazheng and Liu, Xiao and Wu, Yuchen and Tong, Yuxuan and Li, Qinkai and Ding, Ming and Tang, Jie and Dong, Yuxiao},
  title = {{ImageReward}: Learning and Evaluating Human Preferences for Text-to-Image Generation},
  booktitle = {Advances in Neural Information Processing Systems},
  volume = {36},
  year = {2023},
  url = {https://proceedings.neurips.cc/paper_files/paper/2023/hash/33646ef0ed554145eab65f6250fab0c9-Abstract-Conference.html}
}

@inproceedings{d3po,
  author = {Yang, Kai and Tao, Jian and Lyu, Jiafei and Ge, Chunjiang and Chen, Jiaxin and Shen, Weihan and Zhu, Xiaolong and Li, Xiu},
  title = {Using Human Feedback to Fine-tune Diffusion Models without Any Reward Model},
  booktitle = {Proceedings of the IEEE/CVF Conference on Computer Vision and Pattern Recognition (CVPR)},
  pages = {8941--8951},
  year = {2024},
  url = {https://openaccess.thecvf.com/content/CVPR2024/html/Yang_Using_Human_Feedback_to_Fine-tune_Diffusion_Models_without_Any_Reward_CVPR_2024_paper.html}
}

@inproceedings{dmd,
  author = {Yin, Tianwei and Gharbi, Michaël and Zhang, Richard and Shechtman, Eli and Durand, Frédo and Freeman, William T. and Park, Taesung},
  title = {One-step Diffusion with Distribution Matching Distillation},
  booktitle = {Proceedings of the IEEE/CVF Conference on Computer Vision and Pattern Recognition (CVPR)},
  pages = {6613--6623},
  year = {2024},
  doi = {10.1109/CVPR52733.2024.00632},
  url = {https://openaccess.thecvf.com/content/CVPR2024/html/Yin_One-step_Diffusion_with_Distribution_Matching_Distillation_CVPR_2024_paper.html}
}

@inproceedings{dmd2,
  author = {Yin, Tianwei and Gharbi, Michaël and Park, Taesung and Zhang, Richard and Shechtman, Eli and Durand, Frédo and Freeman, William T.},
  title = {Improved Distribution Matching Distillation for Fast Image Synthesis},
  booktitle = {Advances in Neural Information Processing Systems},
  volume = {37},
  year = {2024},
  doi = {10.52202/079017-1505},
  url = {https://proceedings.neurips.cc/paper_files/paper/2024/hash/54dcf25318f9de5a7a01f0a4125c541e-Abstract-Conference.html}
}

@article{tcd,
  author = {Zheng, Jianbin and Hu, Minghui and Fan, Zhongyi and Wang, Chaoyue and Ding, Changxing and Tao, Dacheng and Cham, Tat-Jen},
  title = {Trajectory Consistency Distillation: Improved Latent Consistency Distillation by Semi-Linear Consistency Function with Trajectory Mapping},
  journal = {arXiv preprint arXiv:2402.19159},
  year = {2024},
  eprint = {2402.19159},
  archivePrefix = {arXiv},
  url = {https://arxiv.org/abs/2402.19159}
}

@inproceedings{diffusionnft,
  author = {Zheng, Kaiwen and Chen, Huayu and Ye, Haotian and Wang, Haoxiang and Zhang, Qinsheng and Jiang, Kai and Su, Hang and Ermon, Stefano and Zhu, Jun and Liu, Ming-Yu},
  title = {{DiffusionNFT}: Online Diffusion Reinforcement with Forward Process},
  booktitle = {International Conference on Learning Representations},
  year = {2026},
  url = {https://proceedings.iclr.cc/paper_files/paper/2026/hash/d8e68ddfe22520b45b8fb8d5cbde5a21-Abstract-Conference.html}
}

@article{crd,
  author = {Zhu, Yuanzhi and Wang, Xi and Lathuilière, Stéphane and Kalogeiton, Vicky},
  title = {Diffusion Reinforcement Learning via Centered Reward Distillation},
  journal = {arXiv preprint arXiv:2603.14128},
  year = {2026},
  eprint = {2603.14128},
  archivePrefix = {arXiv},
  url = {https://arxiv.org/abs/2603.14128}
}

@inproceedings{sd3,
  author = {Esser, Patrick and Kulal, Sumith and Blattmann, Andreas and Entezari, Rahim and Müller, Jonas and Saini, Harry and Levi, Yam and Lorenz, Dominik and Sauer, Axel and Boesel, Frederic and Podell, Dustin and Dockhorn, Tim and English, Zion and Rombach, Robin},
  title = {Scaling Rectified Flow Transformers for High-Resolution Image Synthesis},
  booktitle = {Proceedings of the 41st International Conference on Machine Learning},
  volume = {235},
  pages = {12606--12633},
  year = {2024},
  url = {https://proceedings.mlr.press/v235/esser24a.html}
}

@inproceedings{sana,
  author = {Xie, Enze and Chen, Junsong and Chen, Junyu and Cai, Han and Tang, Haotian and Lin, Yujun and Zhang, Zhekai and Li, Muyang and Zhu, Ligeng and Lu, Yao and Han, Song},
  title = {{SANA}: Efficient High-Resolution Image Synthesis with Linear Diffusion Transformers},
  booktitle = {International Conference on Learning Representations},
  year = {2025},
  url = {https://proceedings.iclr.cc/paper_files/paper/2025/hash/34345e243156da67605d4b63d71c8d98-Abstract-Conference.html}
}

@inproceedings{drawbench,
  author = {Saharia, Chitwan and Chan, William and Saxena, Saurabh and Li, Lala and Whang, Jay and Denton, Emily and Seyed Ghasemipour, Seyed Kamyar and Ayan, Burcu Karagol and Mahdavi, S. Sara and Lopes, Rapha Gontijo and Salimans, Tim and Ho, Jonathan and Fleet, David J. and Norouzi, Mohammad},
  title = {Photorealistic Text-to-Image Diffusion Models with Deep Language Understanding},
  booktitle = {Advances in Neural Information Processing Systems},
  volume = {35},
  year = {2022},
  url = {https://proceedings.neurips.cc/paper_files/paper/2022/hash/ec795aeadae0b7d230fa35cbaf04c041-Abstract.html}
}

@article{ppocr,
  author = {Du, Yuning and Li, Chenxia and Guo, Ruoyu and Yin, Xiaoting and Liu, Weiwei and Zhou, Jun and Bai, Yifan and Yu, Zilin and Yang, Yehua and Dang, Qingqing and Wang, Haoshuang},
  title = {{PP-OCR}: A Practical Ultra Lightweight {OCR} System},
  journal = {arXiv preprint arXiv:2009.09941},
  year = {2020},
  eprint = {2009.09941},
  archivePrefix = {arXiv},
  url = {https://arxiv.org/abs/2009.09941}
}

@article{unifiedreward,
  author = {Wang, Yibin and Zang, Yuhang and Li, Hao and Jin, Cheng and Wang, Jiaqi},
  title = {Unified Reward Model for Multimodal Understanding and Generation},
  journal = {arXiv preprint arXiv:2503.05236},
  year = {2025},
  eprint = {2503.05236},
  archivePrefix = {arXiv},
  url = {https://arxiv.org/abs/2503.05236}
}

@misc{laion_aesthetics,
  author = {{LAION}},
  title = {{LAION-Aesthetics}},
  year = {2022},
  url = {https://laion.ai/blog/laion-aesthetics/}
}
    \bibliographystyle{iclr2027_conference}

    \appendix
    \section{Method Details and Supplementary Theory}
    \label{app:method-details}
    \subsection{Symbol Convention}
    \label{app:symbols}
    Table~\ref{tab:symbols} summarizes the main symbols used throughout the method and analysis. We omit the round index in single-round derivations and restore it when discussing the per-round target.

    \begin{table}[t]
    \centering
    \caption{Main notation used throughout the method and analysis.}
    \label{tab:symbols}
    \small
    \begin{tabular}{p{0.24\linewidth}p{0.68\linewidth}}
    \toprule
    Symbol & Meaning \\
    \midrule
    $G_\phi$ & Four-step student generator with parameters $\phi$. \\
    $p_\phi$, $p_{\phi,t}$ & Clean-sample distribution generated by $G_\phi$ and the noisy marginal induced by the forward process at time $t$; at round $k$, $p_{\phi_k}$ and $p_{\phi_k,t}$. \\
    $x_0$ & Clean sample generated by the student. \\
    $x_t$ & Forward-noised sample at time $t$. \\
    $u_t$ & Conditional velocity of the forward path at $x_t$. \\
    $v_\phi$, $v_{\phi,t}$ & Ideal marginal velocity field of the student distribution $p_\phi$, with the time-indexed field written as $v_{\phi,t}$. \\
    $p_{\mathrm{ref}}$, $p_{\mathrm{ref},t}$, $v_{\mathrm{ref}}$, $v_{\mathrm{ref},t}$ & Fixed reference distribution, its noisy marginal at time $t$, and the corresponding marginal velocity fields. \\
    $r(x_0)$ & Normalized and clipped bounded reward weight. \\
    $\theta$, $v_\theta$ & Reward Score parameters and the full marginal velocity field produced by the model. \\
    $\bar\theta$, $v_{\bar\theta}$ & EMA parameters of Reward Score and the corresponding marginal velocity field; before the Reward Score update, $v_{\bar\theta}$ is the detached estimate of the current student's marginal field. \\
    $\hat v_\phi$ & Estimate of $v_\phi$ fitted to the student buffer. \\
    $v_\theta^*$ & Population-optimal marginal velocity field of the DiffusionNFT objective without fixed-reference regularization. \\
    $v_{\rm reg}^*$ & Population-optimal marginal velocity field after adding fixed-reference regularization. \\
    $q_t$ & Unregularized target marginal distribution corresponding to $v_\theta^*$. \\
    $q_t^{\mathrm{reg}}$ & Target marginal distribution after adding fixed-reference regularization. \\
    $\rho$ & Mixture coefficient between the current-student target and the fixed-reference target, $\beta/(\beta+\lambda_{\mathrm{ref}})$. \\
    $\bar r_t(x_t)$ & Conditional expected reward given $x_t$, $\E[r(x_0)\mid x_t]$. \\
    \bottomrule
    \end{tabular}
    \end{table}

    In the implementation, the fixed reference field is the frozen reference-model field. Coefficients used only in the analysis are defined when they first appear.

    \subsection{Training Algorithm}
    \label{app:algorithm}
    \begin{algorithm}[t]
    \caption{RISE-DMD training.}
    \label{alg:rise}
    \begin{algorithmic}[1]
    \Require Student $G_\phi$, Reward Score parameters $\theta$ and EMA parameters $\bar\theta$, Fake Score $\hat v_\phi$, frozen reference $v_{\mathrm{ref}}$, and black-box reward $R$
    \While{training}
        \State Generate an on-policy student rollout buffer $\mathcal B$
        \State Evaluate $R$ and map normalized within-prompt rewards to $r$
        \State Update $\hat v_\phi$ on $\mathcal B$ with Flow Matching
        \State Use the detached pre-update EMA field $v_{\bar\theta}$ as the current-student field estimate
        \State Construct $v_\theta^+$ and $v_\theta^-$; update $\theta$ with the DiffusionNFT-style loss
        \State Update the EMA parameters immediately after the Reward Score update
        \State Update $G_\phi$ with the DMD loss, using $v_{\bar\theta}$ as the target-side velocity estimate and $\hat v_\phi$ as the current-student field estimate
    \EndWhile
    \State \Return $G_\phi$
    \end{algorithmic}
    \end{algorithm}

    The following subsections provide the closed-form derivations omitted from the main text, the Gaussian forward-process identity, and an analysis of previous-field mismatch. Unless stated otherwise, we fix the prompt condition and omit it from the notation, and use the standard squared population Flow Matching objective. The practical branch normalization, finite optimization, and parameter EMA used in the main method are not assumptions of the analytical derivations below.

    \subsection{Reward-Tilted Targets and Sample-Level Weighting}
    \label{app:reward-weighting}

    \paragraph{Reward-tilted distribution.}
    Reward Forcing's Re-DMD~\citep{rewardforcing} exponentially tilts the reference distribution, as shown in \cref{eq:reward-forcing-target}:
    \begin{equation}
    \tilde q_R(x_0\mid c)
    \propto
    p_{\mathrm{ref}}(x_0\mid c)
    \exp\!\left(\frac{r(x_0,c)}{\beta_R}\right),
    \label{eq:reward-forcing-target}
    \end{equation}
    where $r$ is the terminal reward and $\beta_R$ controls the tilting strength.

    \paragraph{KL gradient for exact target matching.}
    Directly minimizing the KL divergence between the student and reward-tilted distributions decomposes the gradient into the vanilla DMD KL gradient and an additional reward term, as shown in \cref{eq:exact-reward-kl}:
    \begin{equation}
    \nabla_\phi\operatorname{KL}(p_\phi\|\tilde q_R)
    =
    \underbrace{\nabla_\phi\operatorname{KL}(p_\phi\|p_{\mathrm{ref}})}_{\text{vanilla DMD KL gradient}}
    -
    \underbrace{\frac{1}{\beta_R}\nabla_\phi\mathbb E_{p_\phi}[r]}_{\text{additional reward-induced term}}.
    \label{eq:exact-reward-kl}
    \end{equation}

    \paragraph{Reward-weighted gradient used by Reward Forcing.}
    Re-DMD instead uses
    \begin{equation}
    \E\!\left[\sg(w_R)\,g_{\mathrm{DMD}}\right],
    \qquad
    w_R\propto \exp\!\left(\frac{r}{\beta_R}\right).
    \label{eq:reward-weighted-gradient}
    \end{equation}
    This operation only rescales the vanilla DMD gradient in \cref{eq:reward-weighted-gradient} and does not explicitly add the reward-induced term in \cref{eq:exact-reward-kl}. Reward tilting and sample-level reward weighting are therefore generally different. RISE-DMD addresses this distinction by learning the reward-improved marginal velocity field with Reward Score, thereby incorporating the reward-induced gradient direction indirectly without differentiating through the black-box reward.

    \subsection{Gaussian Forward-Process Identity}
    \label{app:gaussian}
    Sections~4.3 and 4.4 use the velocity--score relation under a shared Gaussian forward process. Let
    \[
    x_t=\alpha_t x_0+\sigma_t\epsilon,\qquad
    \epsilon\sim\mathcal N(0,I),\qquad
    u_t=\dot\alpha_t x_0+\dot\sigma_t\epsilon.
    \]
    For any distribution generated by this forward process, let $v_t(x_t)=\E[u_t\mid x_t]$ denote its marginal velocity field. Since
    $\epsilon=(x_t-\alpha_t x_0)/\sigma_t$, we have
    \[
    v_t=\frac{\dot\sigma_t}{\sigma_t}x_t+
    \left(\dot\alpha_t-\frac{\alpha_t\dot\sigma_t}{\sigma_t}\right)\E[x_0\mid x_t].
    \]
    The Gaussian posterior score is
    \[
    \nabla_{x_t}\log p_t(x_t)=
    \frac{\alpha_t\E[x_0\mid x_t]-x_t}{\sigma_t^2}.
    \]
    Eliminating $\E[x_0\mid x_t]$ gives the velocity--score relation for one marginal:
    \[
    v_t^p(x_t)
    =
    \frac{\dot\alpha_t}{\alpha_t}x_t
    +\xi_t\nabla_{x_t}\log p_t(x_t).
    \]
    Therefore, for two distributions $A$ and $B$ following the same forward process, the shared drift term cancels and
    \[
    v_t^A-v_t^B=\xi_t\nabla_{x_t}\log\frac{p_t^A(x_t)}{p_t^B(x_t)},
    \]
    where
    \[
    \xi_t=
    \frac{\sigma_t^2}{\alpha_t}
    \left(
    \dot\alpha_t-
    \frac{\alpha_t\dot\sigma_t}{\sigma_t}
    \right)
    \]
    depends only on the noise schedule of the forward process. This coefficient only relates the score and marginal velocity field under the shared Gaussian forward process; it is not an additional model parameter.

    \subsection{Reward-Reweighted Positive Branch and Conditional Velocity}
    \label{app:positive-branch}
    Section~\ref{sec:nft-preliminaries} defines the DiffusionNFT positive distribution by
    $p_\phi^+(x_0)\propto r(x_0)p_\phi(x_0)$. We now derive the corresponding noisy distribution and velocity field in the same order as the probabilistic construction. Let $p_\phi(x_0)$ denote the current-student distribution and let
    $K_t(x_t\mid x_0)=p(x_t\mid x_0)$ be the shared Gaussian forward kernel. The current-student noisy marginal is
    \[
    p_{\phi,t}(x_t)=\int p_\phi(x_0)K_t(x_t\mid x_0)\,dx_0.
    \]

    Define the normalized positive distribution used by DiffusionNFT:
    \[
    Z_+=\int r(x_0)p_\phi(x_0)\,dx_0
    =\E_{p_\phi}[r(x_0)]>0,
    \qquad
    p_\phi^+(x_0)=\frac{r(x_0)p_\phi(x_0)}{Z_+}.
    \]
    Thus, $p_\phi^+$ is the normalized version of the positive branch in Section~\ref{sec:nft-preliminaries}, rather than an additional distribution introduced by the analysis. Applying the same forward kernel to this distribution gives
    \[
    \begin{aligned}
    p_{\phi,t}^+(x_t)
    &=\int p_\phi^+(x_0)K_t(x_t\mid x_0)\,dx_0\\
    &=\frac{1}{Z_+}\int r(x_0)p_\phi(x_0)K_t(x_t\mid x_0)\,dx_0.
    \end{aligned}
    \]

    The current-student posterior is given by Bayes' rule:
    \[
    p_\phi(x_0\mid x_t)
    =\frac{p_\phi(x_0)K_t(x_t\mid x_0)}{p_{\phi,t}(x_t)}.
    \]
    Substituting this expression into the positive-branch marginal gives
    \[
    \begin{aligned}
    \frac{p_{\phi,t}^+(x_t)}{p_{\phi,t}(x_t)}
    &=\frac{1}{Z_+}
    \int r(x_0)
    \frac{p_\phi(x_0)K_t(x_t\mid x_0)}{p_{\phi,t}(x_t)}\,dx_0 \\
    &=\frac{1}{Z_+}\int r(x_0)p_\phi(x_0\mid x_t)\,dx_0 \\
    &=\frac{\E_{p_\phi}[r(x_0)\mid x_t]}{Z_+}
    =\frac{\bar r_t(x_t)}{Z_+},
    \end{aligned}
    \]
    where
    \[
    \bar r_t(x_t)=\E_{p_\phi}[r(x_0)\mid x_t].
    \]
    Since $Z_+$ is independent of $x_t$, wherever $\bar r_t(x_t)>0$,
    \[
    \nabla_{x_t}\log\frac{p_{\phi,t}^+(x_t)}{p_{\phi,t}(x_t)}
    =\nabla_{x_t}\log\bar r_t(x_t).
    \]
    This shows that the conditional reward is the density ratio between the noisy DiffusionNFT positive branch and the current-student distribution, up to a global normalization constant.

    The same reweighting changes the conditional distribution of $x_0$ at a fixed noisy state. The positive-branch joint density is
    \[
    p_\phi^+(x_0,x_t)
    =p_\phi^+(x_0)K_t(x_t\mid x_0)
    =\frac{r(x_0)p_\phi(x_0)K_t(x_t\mid x_0)}{Z_+}.
    \]
    Dividing by $p_{\phi,t}^+(x_t)$ and using the preceding density-ratio identity gives
    \[
    p_\phi^+(x_0\mid x_t)
    =\frac{r(x_0)p_\phi(x_0\mid x_t)}{\bar r_t(x_t)}.
    \]
    Thus, at a fixed $x_t$, the positive branch is obtained by taking the current-student posterior, weighting each possible clean sample by its reward, and renormalizing by the conditional mean reward.

    Let $u_t$ denote the conditional Flow Matching target associated with $(x_0,x_t)$. The positive-branch marginal velocity is its conditional mean under the reweighted posterior:
    \[
    \begin{aligned}
    v_t^+(x_t)
    &=\E_{p_\phi^+}[u_t\mid x_t] \\
    &=\int u_t(x_0,x_t)p_\phi^+(x_0\mid x_t)\,dx_0 \\
    &=\frac{1}{\bar r_t(x_t)}
      \int u_t(x_0,x_t)r(x_0)p_\phi(x_0\mid x_t)\,dx_0 \\
    &=\frac{\E_{p_\phi}[u_t r(x_0)\mid x_t]}{\bar r_t(x_t)}.
    \end{aligned}
    \]
    The current-student marginal velocity is
    \[
    v_{\phi,t}(x_t)=\E_{p_\phi}[u_t\mid x_t].
    \]
    Consequently,
    \[
    \begin{aligned}
    \bar r_t(x_t)\bigl(v_t^+(x_t)-v_{\phi,t}(x_t)\bigr)
    &=\E_{p_\phi}[u_t r(x_0)\mid x_t]
      -v_{\phi,t}(x_t)\E_{p_\phi}[r(x_0)\mid x_t] \\
    &=\E_{p_\phi}[(u_t-v_{\phi,t})r(x_0)\mid x_t].
    \end{aligned}
    \]
    This is the direct probabilistic meaning of the reward-weighted velocity residual. It is the positive-branch conditional velocity correction relative to the current-student velocity, multiplied by the local normalizing factor $\bar r_t(x_t)$.

    The change in the population optimum can also be seen directly from squared Flow Matching. If the objective is evaluated under the positive-branch joint distribution, then for a fixed $(x_t,t)$,
    \[
    \begin{aligned}
    \mathcal L_{\mathrm{FM}}^+(v\mid x_t)
    &=\E_{p_\phi^+}[\|v-u_t\|_2^2\mid x_t] \\
    &=\|v-v_t^+(x_t)\|_2^2
      +\E_{p_\phi^+}
      [\|u_t-v_t^+(x_t)\|_2^2\mid x_t].
    \end{aligned}
    \]
    The second term is independent of $v$, so
    \[
    \arg\min_v\mathcal L_{\mathrm{FM}}^+(v\mid x_t)=v_t^+(x_t).
    \]
    Thus, reward reweighting changes the population target because it changes the conditional distribution whose mean defines the optimal velocity. This is the precise sense in which the DiffusionNFT positive branch has a different Flow Matching target from the current student.

    Applying the shared-forward-process velocity--score relation from Appendix~\ref{app:gaussian} to the positive branch and the current student gives
    \[
    v_t^+(x_t)-v_{\phi,t}(x_t)
    =\xi_t\nabla_{x_t}\log\frac{p_{\phi,t}^+(x_t)}{p_{\phi,t}(x_t)}
    =\xi_t\nabla_{x_t}\log\bar r_t(x_t).
    \]
    Multiplying by $\bar r_t(x_t)$ and using the conditional-velocity identity above yields
    \[
    \E_{p_\phi}[(u_t-v_{\phi,t})r(x_0)\mid x_t]
    =\xi_t\nabla_{x_t}\bar r_t(x_t).
    \]
    The equality therefore follows from one shared probabilistic construction: reward reweighting changes the conditional law of $x_0$ given $x_t$, this changes the positive-branch conditional velocity, and the common Gaussian forward process converts the velocity difference into the gradient of the conditional reward. It is not an accidental numerical equality between two independently derived expressions.

    In the ideal population analysis of Sections~4.3--4.4, $v_{\bar\theta}$ is identified with the current-student field $v_{\phi,t}$. The practical method replaces this field by the detached pre-update EMA field $v_{\bar\theta}$ during Reward Score training, while Fake Score estimates the current-student field for the subsequent DMD update. The resulting old-field mismatch is analyzed in Appendix~\ref{app:old-field}. Since
    $\E_{p_\phi}[u_t-v_{\phi,t}\mid x_t]=0$, the identity used in Section~4.3 follows as
    \[
    \E_{p_\phi}[(2r-1)(u_t-v_{\phi,t})\mid x_t]
    =2\xi_t\nabla_{x_t}\bar r_t(x_t).
    \]

  Under the ideal identification $v_{\bar\theta}=v_{\phi,t}$, this is exactly the form used in the main-text analysis:
  \[
  \E_{p_\phi}[(u_t-v_{\bar\theta})r(x_0)\mid x_t]
  =\xi_t\nabla_{x_t}\bar r_t(x_t),
  \qquad
  \E_{p_\phi}[(2r-1)(u_t-v_{\bar\theta})\mid x_t]
  =2\xi_t\nabla_{x_t}\bar r_t(x_t).
  \]

    \subsection{Supplementary Closed-Form Derivations}
    \label{app:closed-form}
    This section provides the algebra omitted from Sections~4.3--4.5. For fixed $(x_t,t)$, substituting the positive and negative branches from Section~4.2 into the unregularized squared objective and collecting terms independent of $v_\theta$ into $C(x_t)$ gives
    \[
    \begin{aligned}
    \loss_{\mathrm{NFT}}(v_\theta)
    ={}&C(x_t)
    +\beta\lVert v_\theta-v_{\bar\theta}\rVert_2^2\\
    &-2(v_\theta-v_{\bar\theta})^{\mathsf T}
    \E[(2r-1)(u_t-v_{\bar\theta})\mid x_t].
    \end{aligned}
    \]
    Differentiating with respect to $v_\theta$ and setting the derivative to zero gives the optimum in Section~4.3:
    \[
    v_\theta^*
    =
    v_{\bar\theta}
    +\frac{1}{\beta}
    \E[(2r-1)(u_t-v_{\bar\theta})\mid x_t].
    \]
    In the population analysis, $v_{\bar\theta}$ is the velocity field of the current on-policy marginal, so $\E[u_t-v_{\bar\theta}\mid x_t]=0$ and
    \[
    v_\theta^*
    =
    v_{\bar\theta}
    +\frac{2}{\beta}
    \E[r(x_0)(u_t-v_{\bar\theta})\mid x_t].
    \]
    Substituting the Gaussian posterior identity from Appendix~\ref{app:gaussian} and then applying the velocity--score relation gives the reward-tilted target in Section~4.4:
    \[
    q_t(x_t)
    \propto
    p_{\phi,t}(x_t)
    \exp\!\left(
    \frac{2}{\beta}\bar r_t(x_t)
    \right).
    \]
    We next add the fixed-reference term. Completing the square in the unregularized objective gives
    \[
    \loss_{\mathrm{RS}}(v_\theta\mid x_t,t)
    =
    \beta\lVert v_\theta-v_\theta^*\rVert_2^2
    +
    \lambda_{\mathrm{ref}}\lVert v_\theta-v_{\mathrm{ref}}\rVert_2^2
    +C(x_t,t).
    \]
    Its derivative with respect to $v_\theta$ is
    \[
    2\beta(v_\theta-v_\theta^*)
    +2\lambda_{\mathrm{ref}}(v_\theta-v_{\mathrm{ref}}).
    \]
    Setting this derivative to zero and defining
    $\rho=\beta/(\beta+\lambda_{\mathrm{ref}})$ gives
    \[
    v_{\mathrm{reg}}^*
    =
    \frac{\beta v_\theta^*+\lambda_{\mathrm{ref}}v_{\mathrm{ref}}}
    {\beta+\lambda_{\mathrm{ref}}}
    =
    \rho v_\theta^*+(1-\rho)v_{\mathrm{ref}}.
    \]
    To identify the associated marginal, apply the velocity--score relation from Appendix~\ref{app:gaussian} to the two component fields:
    \[
    v_\theta^*
    =v_{\bar\theta}+\xi_t\nabla_{x_t}\log\frac{q_t}{p_{\phi,t}},
    \qquad
    v_{\mathrm{ref}}
    =v_{\bar\theta}+\xi_t\nabla_{x_t}\log\frac{p_{\mathrm{ref},t}}{p_{\phi,t}}.
    \]
    Substitution into the convex combination yields
    \[
    \begin{aligned}
    v_{\mathrm{reg}}^*
    & =v_{\bar\theta}+\xi_t\nabla_{x_t}\!\left[
    \rho\log\frac{q_t}{p_{\phi,t}}
    +(1-\rho)\log\frac{p_{\mathrm{ref},t}}{p_{\phi,t}}
    \right] \\
    & =v_{\bar\theta}+\xi_t\nabla_{x_t}
    \log\frac{q_t^\rho p_{\mathrm{ref},t}^{1-\rho}}
    {p_{\phi,t}}.
    \end{aligned}
    \]
    Therefore, integration with respect to $x_t$, with the normalization factor absorbed into the proportionality constant, gives
    \[
    q_t^{\mathrm{reg}}(x_t)
    \propto
    q_t(x_t)^\rho p_{\mathrm{ref},t}(x_t)^{1-\rho}.
    \]
    Substituting
    $q_t\propto p_{\phi,t}\exp(2\bar r_t/\beta)$ and using
    $\rho/\beta=1/(\beta+\lambda_{\mathrm{ref}})$ gives
    \[
    q_t^{\mathrm{reg}}(x_t)
    \propto
    p_{\phi,t}(x_t)^\rho p_{\mathrm{ref},t}(x_t)^{1-\rho}
    \exp\!\left(
    \frac{2}{\beta+\lambda_{\mathrm{ref}}}\bar r_t(x_t)
    \right).
    \]
    Writing the normalization constant as $Z_t$, its log density is
    \[
    \log q_t^{\mathrm{reg}}
    =
    \rho\log p_{\phi,t}
    +(1-\rho)\log p_{\mathrm{ref},t}
    +\frac{2}{\beta+\lambda_{\mathrm{ref}}}\bar r_t
    -\log Z_t.
    \]
    Let $\tilde p_t$ be any normalized candidate marginal optimized in the current round. Substituting the expression above into
    $\KL(\tilde p_t\|q_t^{\mathrm{reg}})=\E_{\tilde p_t}[\log \tilde p_t-\log q_t^{\mathrm{reg}}]$ gives
    \[
    \begin{aligned}
    \KL(\tilde p_t\|q_t^{\mathrm{reg}})
    ={}&
    \rho\KL(\tilde p_t\|p_{\phi,t})
    +(1-\rho)\KL(\tilde p_t\|p_{\mathrm{ref},t}) \\
    &-\frac{2}{\beta+\lambda_{\mathrm{ref}}}\E_{\tilde p_t}[\bar r_t]
    +\log Z_t.
    \end{aligned}
    \]
    Multiplying by $(\beta+\lambda_{\mathrm{ref}})/2$ yields
    \[
    \begin{aligned}
    \frac{\beta+\lambda_{\mathrm{ref}}}{2}\KL(\tilde p_t\|q_t^{\mathrm{reg}})
    ={}&
    \frac{\beta}{2}\KL(\tilde p_t\|p_{\phi,t})
    +
    \frac{\lambda_{\mathrm{ref}}}{2}\KL(\tilde p_t\|p_{\mathrm{ref},t})\\
    &-\E_{\tilde p_t}[\bar r_t]
    +\frac{\beta+\lambda_{\mathrm{ref}}}{2}\log Z_t.
    \end{aligned}
    \]
    The last term is independent of $\tilde p_t$. Hence minimizing the left-hand side is equivalent to maximizing expected reward under KL penalties to the current student and the fixed reference, and the unique normalized optimum is $q_t^{\mathrm{reg}}$.

    \subsection{Old-Field Mismatch}
    \label{app:old-field}
    In practice, Reward Score uses an EMA field as $v_{\bar\theta}$, which need not exactly equal the current rollout field. Let
    \[
    h=v_{\bar\theta},\qquad e=h-v_\phi,\qquad m=\E_{p_\phi}[r\mid x_t].
    \]
    Using the same squared objective and centering the positive and negative branches at $h$, let $v_{\rm reg}^*(h)$ denote the population-optimal output of the full Reward Score objective when the previous field is $h$. Direct expansion gives
    \[
    v_{\rm reg}^*(h)=v_{\rm reg}^*(v_\phi)+
    \frac{\beta-(2m-1)}{\beta+\lambda_{\mathrm{ref}}}e.
    \]
    Since $r\in[0,1]$,
    \[
    \left\|v_{\rm reg}^*(h)-v_{\rm reg}^*(v_\phi)\right\|
    \leq \frac{\beta+1}{\beta+\lambda_{\mathrm{ref}}}\|h-v_\phi\|.
    \]
    This result shows that previous-field mismatch directly affects the reward-field target. Under ideal, sufficiently accurate DMD fitting, the student matches the previous Reward Score EMA, so $v_{\bar\theta}=v_\phi$ and the EMA can directly serve as the previous field in the next round. Using the Fake Score instead requires another estimate of the current student field, whose online fitting error enters the new reward-field target and may propagate and accumulate across rounds. With finite training, projection and tracking errors remain between the EMA and the student field; Section~5.4 compares the two choices in a controlled experiment.

    \subsection{An Idealized Multi-Round Special Case}
    \label{app:multiround}
    Under an additional cross-time compatibility assumption, one can derive a clean-space multi-round recursion. The assumption requires that the time-indexed target marginals in each round are all generated by one clean distribution and that DMD exactly matches that distribution. With a fixed reward transform, the clean endpoint update is
    \[
    p_{\phi_{k+1}}(x_0)\propto p_{\phi_k}(x_0)^\rho p_{\mathrm{ref}}(x_0)^{1-\rho}
    \exp\!\left(\frac{2}{\beta+\lambda_{\mathrm{ref}}}r(x_0)\right).
    \]
    After $K$ rounds,
    \[
    p_{\phi_K}\propto p_{\phi_0}^{\rho^K}p_{\mathrm{ref}}^{1-\rho^K}
    \exp\!\left(\frac{2}{\beta+\lambda_{\mathrm{ref}}}\frac{1-\rho^K}{1-\rho}r\right).
    \]
    For $\lambda_{\mathrm{ref}}>0$, $0<\rho<1$, and under these idealized assumptions,
    \[
    p_{\phi_K}\longrightarrow p_{\mathrm{ref}}
    \exp\!\left(\frac{2}{\lambda_{\mathrm{ref}}}r\right)/Z.
    \]
    This result describes only an idealized clean-space iteration under the additional compatibility and exact-projection assumptions. The main theoretical results for RISE-DMD are the population-optimal field, the time-indexed target marginal, and the regularized reward objective in Sections~4.3--4.5; this appendix result does not provide a global convergence guarantee for the practical training algorithm.

    \section{Experimental Details and Additional Results}
    \label{app:experimental-details}
    \subsection{Shared Experimental Protocol and Hyperparameters}
    \label{app:exp-details}
    Trainable adapters use the low-rank parameterization introduced by LoRA~\citep{lora}. The main evaluation uses the Pick-a-Pic prompts~\citep{pickapic} and reports CLIPScore and HPSv2.1 following their original definitions~\citep{clipscore,hpsv2}. For training, we divide raw PickScore by 26 and raw CLIPScore by 100, then sum the scaled scores and HPSv2.1 for each image. Each round uses 48 prompt groups with 24 samples per group. Within each group, we center the combined rewards and normalize by the group standard deviation before clipping the advantages to $[-1,1]$ and mapping them to preference weights.

    The Reward Score branch losses use the self-normalized $x_0$ regression from DiffusionNFT. For each branch, $L^\pm=\|x_0^\pm-x_0\|_2^2/\operatorname{sg}(\operatorname{mean}|x_0^\pm-x_0|)$, where $x_0^\pm=x_t-\sigma v_\theta^\pm$. The two branch normalizers are computed separately. This branch normalization is distinct from the prompt-wise reward normalization used to construct the advantages.

    \begin{table}[t]
    \centering
    \caption{Shared training protocol and hyperparameters for the main SD3.5 Medium RISE-DMD experiment.}
    \label{tab:hyperparameters}
    \scriptsize
    \begin{tabular}{p{0.30\linewidth}p{0.62\linewidth}}
    \toprule
    Item & Setting \\
    \midrule
    Training reward & PickScore / 26 + CLIPScore / 100 + HPSv2.1, followed by prompt-wise centering. \\
    Policy and reference coefficients & $\beta=1.0$, $\lambda_{\mathrm{ref}}=0.01$. \\
    Reward Score learning rate & $5\times10^{-5}$. \\
    Advantage processing & Group-standard-deviation normalization with clipping bound $1.0$. \\
    Reward Score EMA & Type-1 for the main experiment, $d_i=\min(0.001i,0.5)$; Type-2 for OCR, $d_i=0$ for $i\leq75$ and $d_i=\min(0.0075(i-75),0.999)$ afterwards. \\
    Field time sampling & Shifted uniform with shift 3, $\sigma=3u/(1+2u)$ and $u\sim\mathcal U(0,1)$; field stages draw times independently. \\
    LoRA & Rank 32 and alpha 64, with separate student, Fake Score, and Reward Score adapters. \\
    Reward Score initialization & Copy the Fake Score parameters once after DMD warm-up and synchronize the EMA. \\
    Rollouts per update & 48 prompt groups $\times$ 24 samples = 1,152 four-NFE Euler rollouts with shift 3. \\
    Optimizer updates & One optimizer step each for Fake Score, Reward Score, and the student; two field-supervision times per rollout sample. \\
    Schedule and compute & 1,500 DMD warm-up steps followed by 900 RISE-DMD updates; 212.6 GPU-hours on 8$\times$A100. \\
    \bottomrule
    \end{tabular}
    \end{table}

    \subsection{Reward Normalization and Clipping Ablation}
    \label{app:reward-normalization}
    We compare three reward-processing configurations to examine the effect of normalization and clipping. All configurations use the same reward combination, initialization, prompts, sampler, reference coefficient, and training budget. ``Global std'' and ``group std'' denote global and within-group standard-deviation normalization, respectively; $\mathrm{clip}$ is the clipping bound.

    \begin{table}[t]
    \centering
    \caption{Reward normalization and clipping configurations on SD3.5 Medium.}
    \label{tab:ablation}
    \scriptsize
    \setlength{\tabcolsep}{2.5pt}
    \begin{tabular}{lcccccc}
    \toprule
    Configuration & PickScore $\uparrow$ & CLIPScore $\uparrow$ & HPSv2.1 $\uparrow$ & Aesthetic $\uparrow$ & ImageReward $\uparrow$ & UnifiedReward $\uparrow$ \\
    \midrule
    Global std, $\mathrm{clip}=0.5$ & \textbf{23.000} & \textbf{0.293} & \underline{0.342} & \textbf{6.522} & \underline{1.485} & \underline{0.724} \\
    Global std, $\mathrm{clip}=1.0$ & 22.624 & \textbf{0.293} & 0.327 & 6.382 & 1.437 & 0.706 \\
    \textbf{Group std, $\mathrm{clip}=1.0$} & \underline{22.990} & \underline{0.292} & \textbf{0.353} & \underline{6.521} & \textbf{1.519} & \textbf{0.727} \\
    \bottomrule
    \end{tabular}
    \end{table}

    With global standard deviation, increasing the clipping bound from $0.5$ to $1.0$ reduces the overall results. At $\mathrm{clip}=1.0$, group-standard-deviation normalization gives higher HPSv2.1, ImageReward, and UnifiedReward. Considering all six metrics, we use group std with $\mathrm{clip}=1.0$ in the main experiment.

    \subsection{Hyperparameter Sensitivity}
    \label{app:sensitivity}
    We evaluate the reference coefficient, policy coefficient, and number of field-supervision times with one-factor-at-a-time ablations on Pick-a-Pic. Within each sweep, each run starts from the same DMD checkpoint, changes one setting from the main configuration ($\lambda_{\mathrm{ref}}=10^{-2}$, $\beta=1$, and two supervision times), and is evaluated after 200 RISE-DMD updates. The reported scores are means $\pm$ sample standard deviations over three generation seeds. LPIPS measures within-prompt diversity, and training costs are reported in GPU-hours when available.

    \paragraph{Reference coefficient $\lambda_{\mathrm{ref}}$.}
    \begin{table}[t]
    \centering
    \caption{Sensitivity to the fixed-reference coefficient after 200 RISE-DMD updates.}
    \label{tab:lambda-sensitivity}
    \scriptsize
    \resizebox{\linewidth}{!}{\begin{tabular}{@{}lccccccc@{}}
    \toprule
    $\lambda_{\mathrm{ref}}$ & PickScore & CLIPScore & HPSv2.1 & Aesthetic & ImageReward & UnifiedReward & LPIPS \\
    \midrule
    0 & 22.452 $\pm$ 0.003 & 0.2815 $\pm$ 0.0003 & \textbf{0.3484} $\pm$ 0.0002 & \textbf{6.646} $\pm$ 0.004 & 1.384 $\pm$ 0.004 & 0.7090 $\pm$ 0.0004 & 0.563 \\
    $10^{-4}$ & 22.544 $\pm$ 0.004 & 0.2838 $\pm$ 0.0001 & 0.3483 $\pm$ 0.0001 & 6.637 $\pm$ 0.001 & \textbf{1.439} $\pm$ 0.002 & \textbf{0.7130} $\pm$ 0.0009 & 0.538 \\
    \textbf{$10^{-2}$ (default)} & \textbf{22.672} $\pm$ 0.004 & \textbf{0.2906} $\pm$ 0.0003 & 0.3432 $\pm$ 0.0001 & 6.529 $\pm$ 0.004 & 1.401 $\pm$ 0.005 & 0.7097 $\pm$ 0.0013 & \textbf{0.594} \\
    0.1 & 21.837 $\pm$ 0.010 & 0.2839 $\pm$ 0.0005 & 0.3009 $\pm$ 0.0001 & 6.201 $\pm$ 0.002 & 1.044 $\pm$ 0.003 & 0.6850 $\pm$ 0.0010 & 0.654 \\
    \bottomrule
    \end{tabular}}
    \end{table}

    A weak reference term ($\lambda_{\mathrm{ref}}\leq10^{-4}$) raises HPSv2.1 and Aesthetic but lowers PickScore and CLIPScore while reducing LPIPS. The default gives the best PickScore and CLIPScore and the highest LPIPS among the well-performing settings. A strong reference term ($\lambda_{\mathrm{ref}}=0.1$) lowers all six metrics; its higher LPIPS is accompanied by lower reward and can reflect artifacts rather than useful diversity.

    \paragraph{Policy coefficient $\beta$.}
    \begin{table}[t]
    \centering
    \caption{Sensitivity to the policy coefficient after 200 RISE-DMD updates. This table comes from an independent single-seed $\beta$ ablation (evaluated over three generation seeds), so its $\beta=1$ row differs slightly from the shared default in Tables~\ref{tab:lambda-sensitivity} and~\ref{tab:time-sensitivity}.}
    \label{tab:beta-sensitivity}
    \scriptsize
    \resizebox{\linewidth}{!}{\begin{tabular}{@{}lcccccc@{}}
    \toprule
    $\beta$ & PickScore & CLIPScore & HPSv2.1 & Aesthetic & ImageReward & UnifiedReward \\
    \midrule
    0.1 & 22.599 $\pm$ 0.001 & 0.2865 $\pm$ 0.0001 & 0.3363 $\pm$ 0.0001 & 6.531 $\pm$ 0.004 & 1.414 $\pm$ 0.003 & \textbf{0.7163} $\pm$ 0.0026 \\
    \textbf{1 (default)} & 22.423 $\pm$ 0.005 & \textbf{0.2882} $\pm$ 0.0004 & 0.3285 $\pm$ 0.0001 & 6.372 $\pm$ 0.005 & 1.334 $\pm$ 0.006 & 0.7094 $\pm$ 0.0012 \\
    10 & \textbf{22.607} $\pm$ 0.003 & 0.2855 $\pm$ 0.0003 & \textbf{0.3465} $\pm$ 0.0002 & \textbf{6.553} $\pm$ 0.007 & \textbf{1.430} $\pm$ 0.008 & 0.7010 $\pm$ 0.0024 \\
    \bottomrule
    \end{tabular}}
    \end{table}

    Across two orders of magnitude, the metrics show no monotonic trend with $\beta$. The changes are modest relative to the main method differences, so the main result does not depend on a narrow policy-coefficient choice.

    \paragraph{Number of field-supervision times.}
    \begin{table}[t]
    \centering
    \caption{Sensitivity to the number of field-supervision times per rollout sample.}
    \label{tab:time-sensitivity}
    \scriptsize
    \resizebox{\linewidth}{!}{\begin{tabular}{@{}lcccccccc@{}}
    \toprule
    Times & PickScore & CLIPScore & HPSv2.1 & Aesthetic & ImageReward & UnifiedReward & LPIPS & GPU-h \\
    \midrule
    \textbf{2 (default)} & 22.672 $\pm$ 0.004 & 0.2906 $\pm$ 0.0003 & 0.3432 $\pm$ 0.0001 & 6.529 $\pm$ 0.004 & 1.401 $\pm$ 0.005 & 0.7097 $\pm$ 0.0013 & \textbf{0.594} & \textbf{47.2} \\
    4 & \textbf{22.743} $\pm$ 0.005 & \textbf{0.2911} $\pm$ 0.0004 & 0.3426 $\pm$ 0.0002 & 6.502 $\pm$ 0.007 & 1.432 $\pm$ 0.004 & \textbf{0.7182} $\pm$ 0.0018 & 0.566 & 68.0 \\
    8 & 22.520 $\pm$ 0.007 & 0.2832 $\pm$ 0.0005 & \textbf{0.3477} $\pm$ 0.0002 & \textbf{6.648} $\pm$ 0.001 & \textbf{1.445} $\pm$ 0.006 & 0.7107 $\pm$ 0.0017 & 0.569 & 109.6 \\
    \bottomrule
    \end{tabular}}
    \end{table}

    More supervision times produce mixed metric changes at substantially higher training cost. Four times improve PickScore, CLIPScore, ImageReward, and UnifiedReward, while eight times improve HPSv2.1, Aesthetic, and ImageReward. Training cost grows by 1.4$\times$ and 2.3$\times$ relative to two times, so two supervision times are a cost-effective default.

    \subsection{OCR Stability and Warm-up}
    \label{app:ocr-curves}
\begin{figure}[t]
      \centering
      \includegraphics[width=0.98\linewidth]{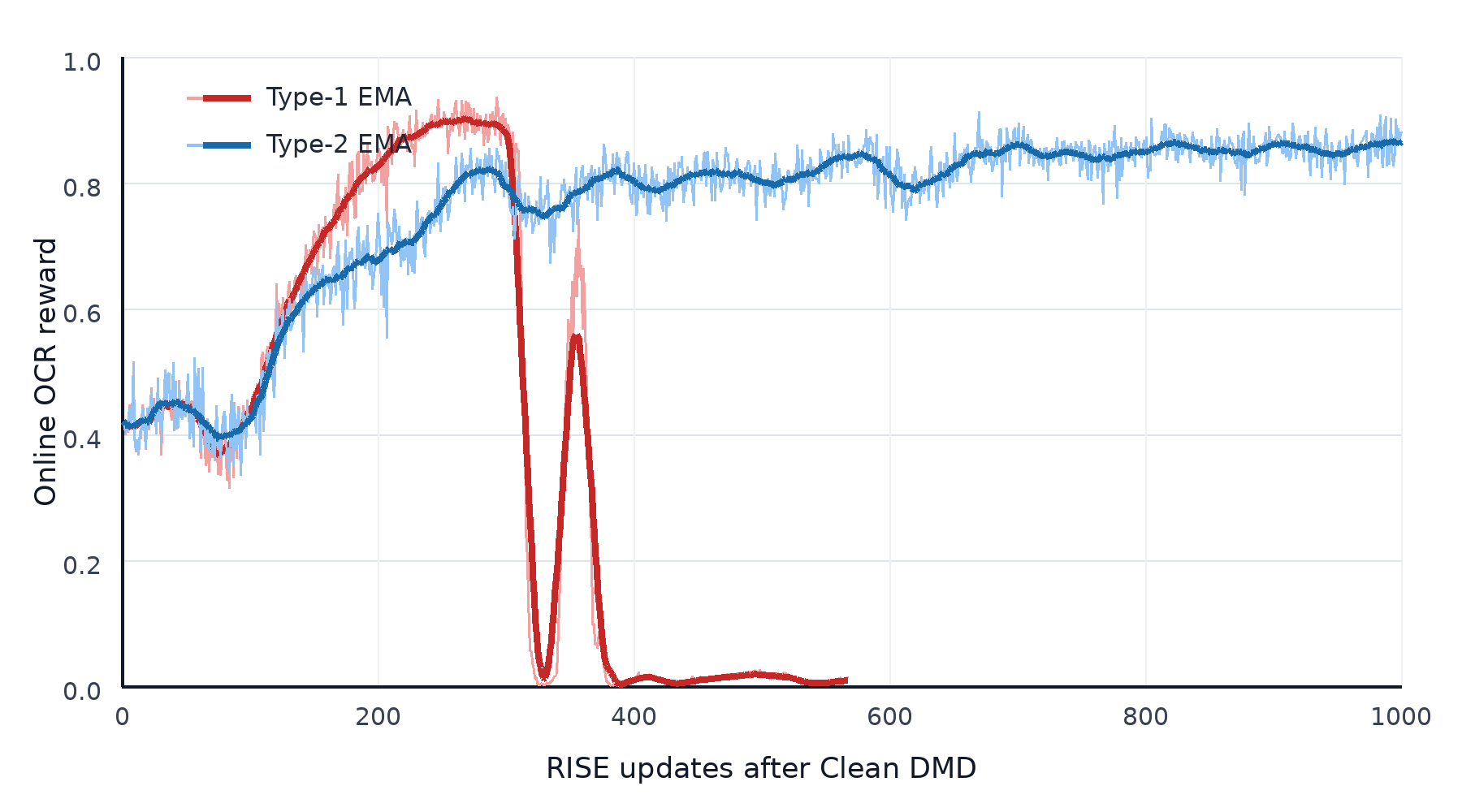}
      \caption{Online OCR reward under two Reward Score EMA schedules.}
      \label{fig:ocr}
    \end{figure}

    Figure~\ref{fig:ocr} shows the online OCR reward starting from the earlier DMD step-1500 checkpoint under two Reward Score EMA schedules. Type-1 climbs faster (peaking near 0.90) but collapses sharply after roughly 300 updates, whereas Type-2 improves more slowly and remains stable through 1,000 updates. In a separate run starting from a longer DMD step-4000 warm-up, Type-1 reaches about 0.95 and degrades later after roughly 950 updates (with the final 100 updates averaging about 0.39). A longer DMD warm-up improves early reward learning by providing broader student-distribution coverage, but it does not remove the instability of the faster EMA schedule.

    \subsection{Statistical Uncertainty}
    \label{app:statistical-uncertainty}
    For the main Pick-a-Pic comparison, we compute paired prompt-level 95\% bootstrap confidence intervals. For each prompt, we first average the paired difference over the three generation seeds, then resample prompts with replacement for 10,000 replicates.

    \begin{table}[t]
    \centering
    \caption{Paired prompt-level differences between RISE-DMD and TDM-R1 on the main Pick-a-Pic evaluation.}
    \label{tab:paired-ci}
    \scriptsize
    \begin{tabular}{lrr}
    \toprule
    Metric & Difference & 95\% confidence interval \\
    \midrule
    PickScore & +0.583 & [0.561, 0.606] \\
    CLIPScore & +0.005 & [0.004, 0.006] \\
    HPSv2.1 & +0.015 & [0.014, 0.015] \\
    Aesthetic & +0.100 & [0.089, 0.111] \\
    ImageReward & +0.076 & [0.064, 0.089] \\
    UnifiedReward & +0.035 & [0.032, 0.038] \\
    \bottomrule
    \end{tabular}
    \end{table}

    Across the 30 pairwise comparisons between RISE-DMD and the five baselines, 29 intervals are entirely positive. The exception is CLIPScore against DMDR, whose interval is $[-0.0009,+0.0009]$ and is consistent with a tie. These intervals complement the seed-level standard deviations reported in the main tables.

    \section{Additional Qualitative Results}
    \label{app:qualitative}
    \subsection{Matched-Input Comparisons}
\begin{figure}[t]
      \centering
      \includegraphics[width=0.98\linewidth]{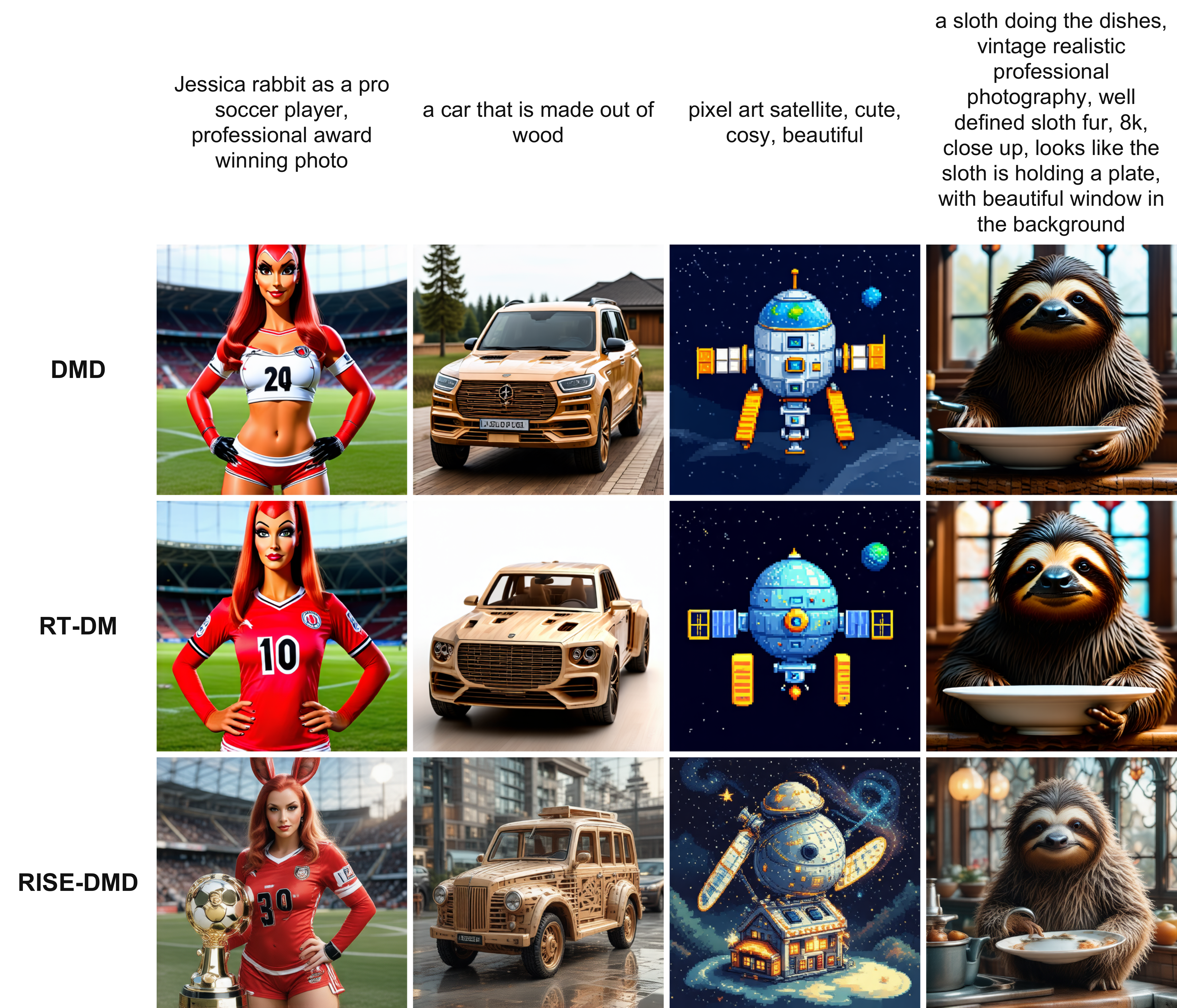}
      \caption{Matched-input comparison of DMD, RT-DM, and RISE-DMD at four NFE.}
      \label{fig:appendix-qual-01}
    \end{figure}

\begin{figure}[t]
      \centering
      \includegraphics[width=0.98\linewidth]{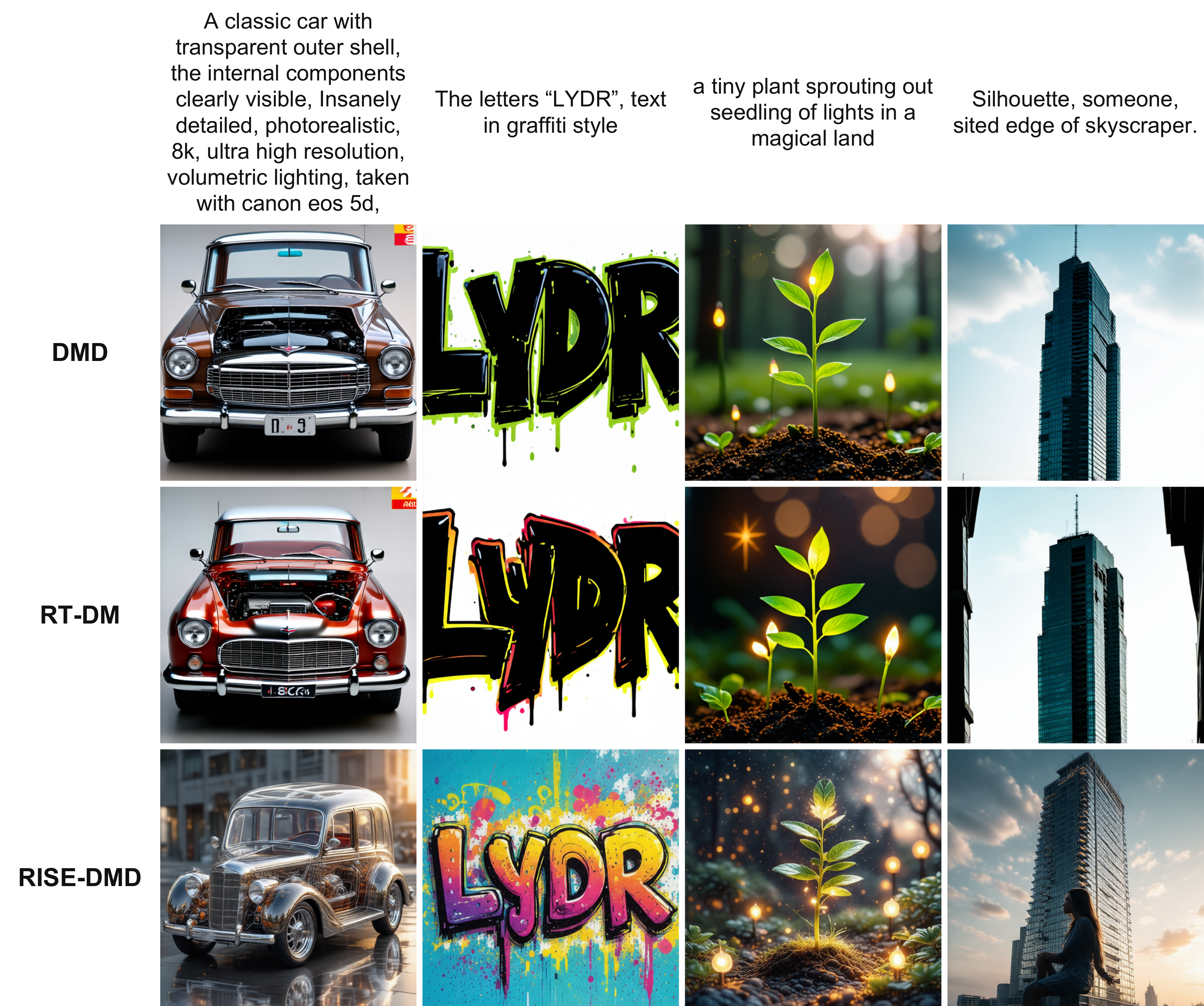}
      \caption{Matched-input comparison of DMD, RT-DM, and RISE-DMD at four NFE.}
      \label{fig:appendix-qual-02}
    \end{figure}

    We provide additional Pick-a-Pic qualitative results beyond Figure~3. Figures~\ref{fig:appendix-qual-01} and~\ref{fig:appendix-qual-02} show matched-input examples. Within each column, DMD, RT-DM, and RISE-DMD use the same prompt, random seed, and initial noise, and all images are generated with four NFE.

    \subsection{Weighted Flow Matching Failure Cases}
\begin{figure}[t]
      \centering
      \includegraphics[width=0.98\linewidth]{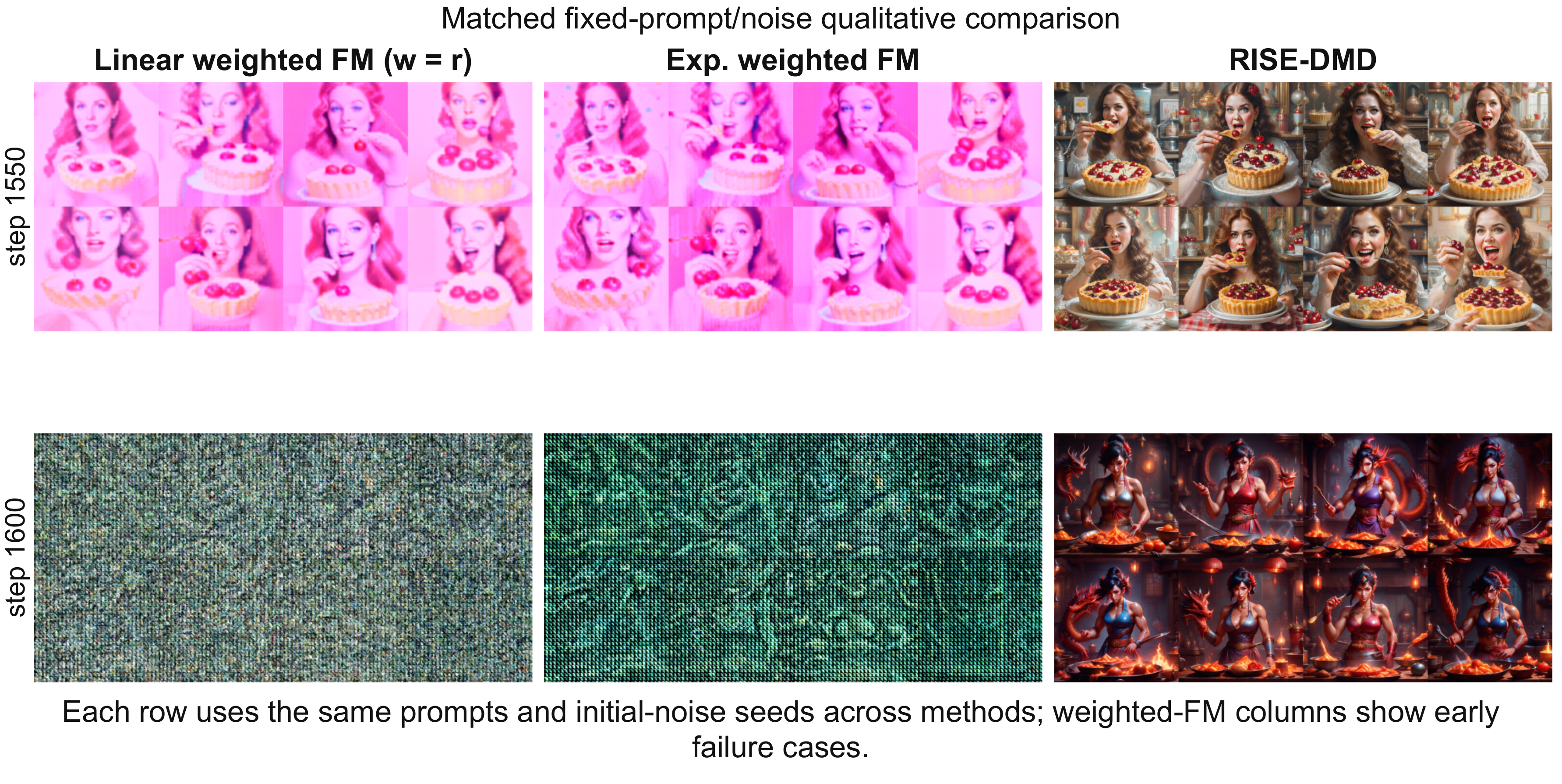}
      \caption{Matched-input comparison of weighted Flow Matching and RISE-DMD.}
      \label{fig:weightedfm-qual}
    \end{figure}

    We provide matched-input qualitative results for the weighted Flow Matching ablation in Section~5.4. Each column uses the same prompt and initial noise for weighted Flow Matching and RISE-DMD; the comparison is shown in Figure~\ref{fig:weightedfm-qual}.

    \end{document}